\RequirePackage{fix-cm}
\documentclass[letterpaper]{article}
\usepackage[preprint]{aaai2027}
\usepackage[hyphens]{url}
\usepackage{graphicx}
\usepackage{natbib}
\usepackage{caption}
\usepackage{booktabs}
\usepackage{multirow}
\usepackage{tabularx}
\usepackage{amsmath,amssymb}
\usepackage[table]{xcolor}
\definecolor{t2row}{gray}{0.92}

\usepackage{array}
\usepackage{listings}
\newcommand{\cw}{C$\rightarrow$W}

\def\UrlFont{\rm}
\title{T$^2$-Cache: Selective Procedural Memory Intervention for Search Agents}
\author{
    Yuming Zhuang\textsuperscript{\rm 1},
    Chuyu Fang\textsuperscript{\rm 2},
    Yiqi Tong\textsuperscript{\rm 3}\corresponding,
    Yiming Zhu\textsuperscript{\rm 3},
    Wei Guo\textsuperscript{\rm 3},
    Fuzhen Zhuang\textsuperscript{\rm 3}\corresponding
}
\affiliations{
    \textsuperscript{\rm 1}Hangzhou International Innovation Institute, Beihang University\\
    \textsuperscript{\rm 2}Xiaohongshu Inc.\\
    \textsuperscript{\rm 3}School of Artificial Intelligence, Beihang University
}

\newcommand{\Ttwo}{T$^2$-Cache}

\providecommand{\nolinkurl}[1]{\url{#1}}

\begin{document}
\maketitle

\begin{abstract}
Retrieving a relevant procedural memory does not guarantee that adding it will
help a search agent. On the wrong question, a strategy that worked elsewhere
can mislead the agent and hurt accuracy. We present \textbf{T$^2$-Cache}
(Twin-Trajectory Cache), a selective memory framework that estimates
both expected gain and downside risk before inserting a memory. For each query,
it scores the top-five retrieved procedures and either inserts at most one safe
procedure or skips memory altogether (abstains). Offline, T$^2$-Cache trains a
small two-head selector for each frozen search agent using 90,000 matched
with-card and without-card rollouts. At deployment, both the acting model and the
memory bank stay frozen, with no reinforcement learning and no extra test-time
rollouts. Across four multi-hop benchmarks, T$^2$-Cache raises Macro EM over
no-memory Search-R1 from 25.1\% to 32.0\% on 3B and from 32.5\% to 38.1\% on
7B. Compared with coverage-matched Contextual Risk, it adds +1.26 and +1.99
Macro EM while lowering union harm from 3.0\% to 2.4\% on 3B and from 2.8\% to
2.1\% on 7B. These results show that deciding when to use a retrieved procedure
is just as important as finding it. Our code is released at \mbox{\url{https://github.com/victorabao5280695-del/T2-Cache}.}
\end{abstract}

\section{Introduction}

Large language model search agents answer complex questions by alternating
reasoning with web or corpus search. Systems such as ReAct, IRCoT, Search-o1,
and Search-R1 have steadily improved how agents write queries and combine
retrieved evidence \cite{yao2023react,trivedi2023ircot,li2025searcho1,jin2025searchr1}.
However, these agents do not remember how they solved earlier problems. Every
new question starts from scratch, even when many multi-hop questions follow the
same search pattern.

Procedural memory addresses this gap by saving how to search rather than
memorizing past answers. Stored routines guide the agent to find a bridge entity
first or to search for two entities separately before comparing them.
Prior work stores past experience either as raw trajectories
or as short summaries such as reflections, guidelines, and workflows
\cite{shinn2023reflexion,zhao2024expel,fu2024autoguide,wang2025awm,wu2025evolver,mi2026skillpro,feng2026expgraph}.
Even with strong retrieval, however, a key decision remains: once a procedure is
retrieved, should the agent actually use it for the current question?

\begin{figure}[!t]
\centering
\includegraphics[width=\columnwidth]{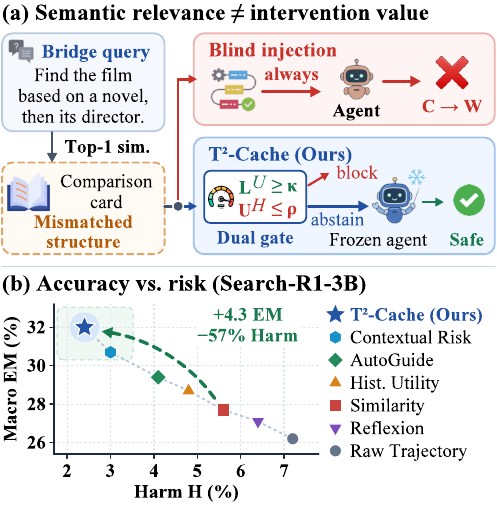}
\caption{Motivation and empirical frontier of T$^2$-Cache. (a) Semantic similarity does not guarantee a helpful intervention: blindly adding a mismatched card can turn a correct answer into a wrong one (C$\rightarrow$W), whereas T$^2$-Cache checks both expected utility and harm to insert at most one safe card or abstain. (b) On Search-R1-3B across four multi-hop benchmarks, T$^2$-Cache achieves higher Macro EM with much lower harm than retrieval-based and adaptive baselines.}
\label{fig:motivation}
\end{figure}

Inserting every retrieved procedure without checking can hurt performance for
three reasons (Figure~\ref{fig:motivation}). First, topical similarity does not
mean a procedure will help. The bridge query in Figure~\ref{fig:motivation}(a)
requires finding a novel's film adaptation before identifying its director.
The top-ranked comparison card calls for independent searches. Following it
can make the agent skip the film lookup and turn a correct answer into a
wrong one \citep{xiong2025memorymanagement}. Second, average
accuracy hides harmful errors. A procedure that helps on average can still flip
some correct answers to wrong ones, cause a sharp drop in partial credit, or
break tool formatting rules. We call these setbacks \textbf{directional harm}.
Avoiding them requires predicting expected gain and downside risk separately.
Third, trying out candidate memories online is too slow and expensive at test
time. The agent therefore has to decide whether to use a memory after seeing the
question, but before running any search tools. Recent risk-aware memory methods
avoid this limitation by updating the acting model, training an RL memory
controller, or testing candidate memories online during execution
\cite{yan2026memoryr1,zhang2026memrl,feng2026expgraph,srivastava2026cmi,iscan2026rscbmc}.

\begin{figure*}[t]
    \centering
    \includegraphics[width=\textwidth]{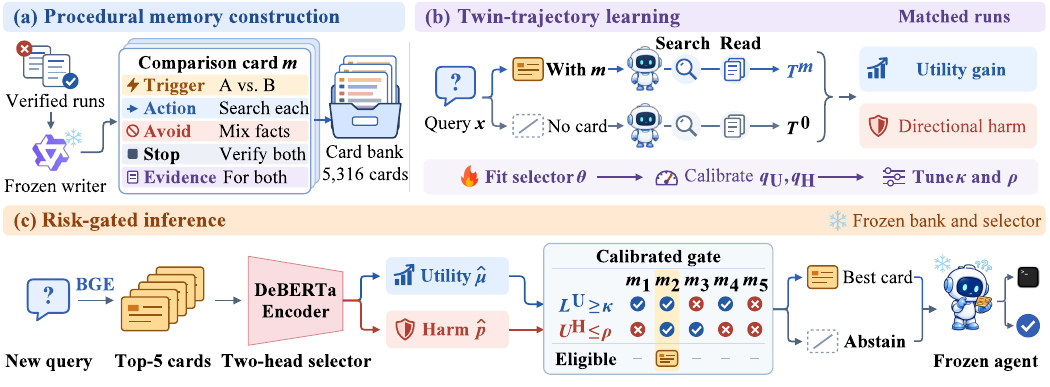}
    \caption{T$^2$-Cache trains utility and harm heads on matched offline rollouts. At test time, the gate admits at most one of five BGE candidates before the frozen agent calls any tools. The bank stays fixed and no counterfactual runs are needed.}
    \label{fig:pipeline}
\end{figure*}

Because a procedure helps only on matching questions, memory admission should be
selective. We build \textbf{T$^2$-Cache} (Twin-Trajectory Cache) around this
idea for frozen search agents (Figure~\ref{fig:pipeline}). First, we turn
verified search trajectories into compact five-field procedural cards that state
when a routine applies, what steps to follow, and when to stop. Next, during an
offline phase, we run twin trajectories on the same frozen agent with and
without each candidate card under identical decoding settings. Comparing the two
outcomes gives direct training labels for expected utility and directional harm.
At test time, T$^2$-Cache works as a read-only procedural cache: a small
two-head selector scores the top-five retrieved cards, and a calibrated
dual-threshold gate either inserts at most one safe card or skips memory before
tool use begins. Neither the acting agent nor the memory bank is updated online,
and no reinforcement learning or test-time counterfactual runs are needed.

Across four multi-hop benchmarks, T$^2$-Cache raises Macro EM over no-memory
Search-R1 from 25.1\% to 32.0\% on 3B and from 32.5\% to 38.1\% on 7B. Compared
with our strongest coverage-matched baseline, Contextual Risk (which uses the
same cards, retriever, encoder, and paired labels), T$^2$-Cache adds +1.26 and
+1.99 Macro EM (computed before rounding) while lowering union harm from 3.0\%
to 2.4\% on 3B and from 2.8\% to 2.1\% on 7B. Our main contributions are:
\begin{itemize}
    \item \textbf{Separating relevance from intervention value.} We treat procedural-memory admission as a risk-aware decision and use offline matched rollouts on a frozen agent to label expected utility and directional harm directly.
    \item \textbf{Structured cards with dual-threshold admission.} We combine five-field procedural cards with a two-head selector and separate utility and harm gates, so a frozen agent adds at most one safe card or abstains before calling search tools.
    \item \textbf{Controlled evaluation and scaling insight.} T$^2$-Cache improves six-set Macro EM on all 12 search agents and reduces search cost on 11 of them. In large banks, selective admission matters more than higher retrieval recall.
\end{itemize}

\section{Related Work}

\textbf{Search agents.}
Early search agents combined chain-of-thought reasoning with external retrieval
\cite{yao2023react,trivedi2023ircot}. More recent work adds document-conditioned
reasoning \cite{li2025searcho1} and reinforcement-learned search policies
\cite{jin2025searchr1}, along with better query planning, parallel retrieval,
and step-level feedback
\cite{li2026sapo,shi2025autorefine,liu2026multisearch,liang2026igsearch,ma2026sdsearch,qian2026plsearch,zhong2026sight}.
These methods improve how an agent searches and verifies evidence, but they do
not decide whether retrieved past experience should be added to the prompt.

\textbf{Experience reuse and procedural memory.}
Another line of work saves past trajectories or compresses them into reusable
notes, including reflections \cite{shinn2023reflexion,zhao2024expel}, guidelines
\cite{fu2024autoguide}, workflows and reasoning rules
\cite{wang2025awm,wu2025evolver,ouyang2026reasoningbank}, skills
\cite{mi2026skillpro}, and graph memories \cite{li2026skillgraph,feng2026expgraph}.
Memp further structures procedural memory into a build, retrieve, and update
cycle \citep{fang2026memp}. Most of these systems choose memories by query or
task similarity, but similarity alone cannot tell whether a memory will help or
hurt on a specific question \cite{zhang2024memorysurvey}.

\textbf{Memory selection and risk-aware admission.}
Existing memory managers rely on different deployment assumptions. AutoGuide
selects offline guidelines for a frozen agent \cite{fu2024autoguide}. Other
methods train an RL memory manager (Memory-R1; \citealp{yan2026memoryr1}),
update an episodic store around a frozen model (MemRL;
\citealp{zhang2026memrl}), or train a retrieval copilot (ExpGraph;
\citealp{feng2026expgraph}). Closer to our risk-aware goal, CMI tests candidate
memories online during execution \cite{srivastava2026cmi}, RSCB-MC learns
abstention with contextual bandits \cite{iscan2026rscbmc}, and MACLA scores
procedures using Bayesian reliability \citep{forouzandeh2026macla}.

Separate evidence channels let SSDA-NER arbitrate between semantic and
structural cues \citep{hou2026structure} and D2C-Routing distinguish content
origin from expression origin \citep{chen2026d2c}. For memory admission,
T$^2$-Cache learns utility and directional harm from matched offline rollouts.
It thresholds the two scores separately, keeping the policy and bank frozen
without online counterfactual runs.

\section{Problem Formulation and Paired Supervision}

\subsection{Procedural Cards and Candidate Retrieval}
\begin{figure}[!ht]
\centering
\includegraphics[width=\columnwidth]{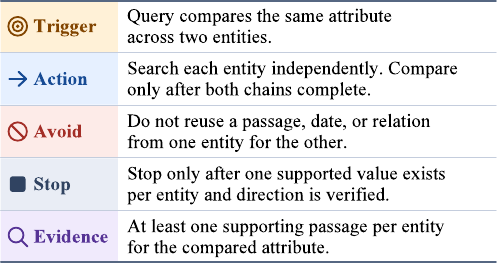}
\caption{Procedural card for two-entity comparisons.}
\label{fig:comparison-card}
\end{figure}

We store each reusable search strategy as a structured five-field memory card
$m = (\text{Trigger},\allowbreak \text{Action},\allowbreak \text{Avoid},\allowbreak \text{Stop},\allowbreak \text{Evidence})$.
These five fields state when to use the strategy, what search steps to take,
what mistakes to avoid, when to stop, and what evidence to check (Figure~\ref{fig:comparison-card}). To prevent answer leakage, a frozen Qwen2.5-7B-Instruct
writer \citep{qwen2025qwen25} writes each card from verified trajectories while
removing source entity names, answers, and question-specific clues. Only cards
that pass validation enter the versioned bank $\mathcal{M}$, and raw
trajectories are never shown to the agent.

Given a query $x$, a frozen bge-small-en-v1.5 retriever \citep{xiao2024cpack}
selects the top $K_{\mathrm{ret}} = 5$ candidate cards $\mathcal{C}_x$ by
cosine similarity. All controlled selectors in our experiments choose from this
exact same shortlist.

\subsection{Matched Intervention Effects}
To measure whether card $m$ actually helps on query $x$, we run a controlled
offline test. The same frozen agent solves $x$ both with and without card $m$,
holding the checkpoint, prompt, search index, and tool budget fixed.
For each $s \in \mathcal{S}$, we initialize both runs with the same
random state. This gives matched
trajectories $T_{xs}^{m} = T(x, m, s)$ and $T_{xs}^{0}$, so the presence of card
$m$ is the only difference between the two runs.

We evaluate each trajectory using answer accuracy, evidence coverage, and search
cost. Let $Y(T)$ be normalized exact match (after lowercasing, removing
punctuation and articles, and normalizing spaces), $F_1(T)$ be token $F_1$ under
the same normalization, $G_x$ be the gold supporting paragraphs, and $E(T)$ be
the paragraphs retrieved during $T$. Gold-paragraph recall and normalized search
cost are
\begin{align}
R(T) &= \frac{|G_x \cap E(T)|}{|G_x|}, \label{eq:support-recall} \\
C(T) &= \tfrac{1}{2}\left[\min\left(\tfrac{N_{\mathrm{call}}(T)}{4}, 1\right)
      + \min\left(\tfrac{N_{\mathrm{tok}}(T)}{2500}, 1\right)\right]. \label{eq:trajectory-cost}
\end{align}
Here $N_{\mathrm{call}}$ is the number of search calls, and $N_{\mathrm{tok}}$
counts only tokens generated by the agent for reasoning, tool calls, and the
final answer (excluding prompts, queries, and retrieved passages). All methods
share the same hard limits of $B_{\mathrm{call}} = 4$ calls and
$B_{\mathrm{tok}} = 2500$ tokens. Trajectory utility is
$U(T) = Y(T) + 0.10 R(T) - 0.05 C(T)$, which prioritizes getting the exact
answer right while giving a small bonus for evidence recall and a small penalty
for extra search cost. These weights are fixed before held-out testing.
Averaging over the three matched pairs gives our supervision labels:
\begin{equation}
\begin{aligned}
\overline{\Delta U}_{xm} &= |\mathcal{S}|^{-1}\sum_{s}\bigl[U(T_{xs}^{m}) - U(T_{xs}^{0})\bigr],\\
H_{xm} &= |\mathcal{S}|^{-1}\sum_{s} H_{xms}.
\end{aligned}
\label{eq:paired-targets}
\end{equation}
Let $V(T) \in \{0, 1\}$ mark whether a trajectory breaks tool formatting rules.
Then $H_{xm} \in \{0, \tfrac{1}{3}, \tfrac{2}{3}, 1\}$ is the soft target for
the harm head, computed as the mean of the binary harm indicator across pairs:
\begin{equation}
\begin{aligned}
H_{xms} = \mathbf{1}\bigl[
  &(Y(T_{xs}^{0}) = 1 \wedge Y(T_{xs}^{m}) = 0)\\
  &\vee (F_1(T_{xs}^{0}) - F_1(T_{xs}^{m}) > 0.25)\\
  &\vee (V(T_{xs}^{0}) = 0 \wedge V(T_{xs}^{m}) = 1)
\bigr].
\end{aligned}
\label{eq:harm-event}
\end{equation}
In simple terms, a card causes directional harm whenever it turns a correct
no-card answer into a wrong one, causes a large $F_1$ drop ($> 0.25$), or
introduces a new tool-protocol error. Expected utility $\overline{\Delta U}_{xm}$
tracks average net gain, while $H_{xm}$ directly captures these harmful failures
instead of hiding them inside an average.

\section{T$^2$-Cache Selector and Admission Pipeline}

\begin{table*}[t]
\centering
\small
\setlength{\tabcolsep}{3.3pt}
\begin{tabular}{lcccccccc}
\toprule
\multicolumn{1}{c}{\multirow{2.5}{*}{Method}} & \multicolumn{2}{c}{ID Multi-hop}
& \multicolumn{2}{c}{OOD Multi-hop}
& \multicolumn{2}{c}{OOD Single-hop}
& \multicolumn{2}{c}{Macro Avg.} \\
\cmidrule(lr){2-3}\cmidrule(lr){4-5}\cmidrule(lr){6-7}\cmidrule(lr){8-9}
& HotpotQA & 2Wiki & MuSiQue & Bamboogle & TriviaQA & PopQA & 2-set ID & 4-set MH \\
\specialrule{0.4pt}{1.5pt}{1.5pt}
\multicolumn{9}{@{}c@{}}{\textit{No reusable experience (each numeric cell reports 3B\,/\,7B)}} \\
\specialrule{0.4pt}{1.5pt}{1.5pt}
\quad Search-R1 (rerun) & 32.3\,/\,37.0 & 31.2\,/\,41.4 & 10.1\,/\,14.6 & 26.7\,/\,36.8 & 53.4\,/\,60.2 & 37.8\,/\,39.4 & 31.8\,/\,39.2 & 25.1\,/\,32.5 \\
\quad Strong Prompt & 32.1\,/\,36.5 & 31.0\,/\,41.1 & 10.4\,/\,14.5 & 26.9\,/\,36.3 & 53.5\,/\,60.1 & 37.9\,/\,39.4 & 31.6\,/\,38.8 & 25.1\,/\,32.1 \\
\specialrule{0.4pt}{1.5pt}{1.5pt}
\multicolumn{9}{@{}c@{}}{\textit{Method-native experience reuse}} \\
\specialrule{0.4pt}{1.5pt}{1.5pt}
\quad Raw Trajectory & 33.4\,/\,38.5 & 32.5\,/\,43.1 & 11.3\,/\,16.1 & 27.5\,/\,37.3 & 54.0\,/\,60.8 & 38.2\,/\,39.8 & 33.0\,/\,40.8 & 26.2\,/\,33.8 \\
\quad Reflexion~\cite{shinn2023reflexion} & 34.7\,/\,39.2 & 33.6\,/\,42.9 & 12.2\,/\,16.3 & 28.0\,/\,38.4 & 54.6\,/\,61.2 & 38.7\,/\,40.1 & 34.2\,/\,41.1 & 27.1\,/\,34.2 \\
\quad ExpeL~\cite{zhao2024expel} & 34.9\,/\,39.6 & 33.9\,/\,42.4 & 12.5\,/\,16.8 & 28.8\,/\,39.2 & 54.8\,/\,61.4 & 38.8\,/\,40.2 & 34.4\,/\,41.0 & 27.5\,/\,34.5 \\
\quad AutoGuide~\cite{fu2024autoguide} & 36.5\,/\,41.2 & 35.2\,/\,42.8 & 14.2\,/\,17.8 & 31.5\,/\,41.6 & 55.6\,/\,62.0 & 39.2\,/\,40.5 & 35.9\,/\,42.0 & 29.4\,/\,35.9 \\
\quad AdaMEM~\cite{zhang2026adamem} & 35.8\,/\,40.5 & 35.0\,/\,42.2 & 13.8\,/\,17.4 & 30.7\,/\,41.1 & 55.2\,/\,61.7 & 39.0\,/\,40.3 & 35.4\,/\,41.4 & 28.8\,/\,35.3 \\
\quad EvolveR~\cite{wu2025evolver} & 34.4\,/\,38.1 & 34.2\,/\,38.1 & 11.9\,/\,17.2 & 28.3\,/\,38.7 & 54.7\,/\,61.0 & 38.8\,/\,40.0 & 34.3\,/\,38.1 & 27.2\,/\,33.0 \\
\specialrule{0.4pt}{1.5pt}{1.5pt}
\multicolumn{9}{@{}c@{}}{\textit{Shared T$^2$ cards (same bank, top-5 IDs, retriever, checkpoint, prompt, and budget)}} \\
\specialrule{0.4pt}{1.5pt}{1.5pt}
\quad Similarity Cards & 34.6\,/\,40.2 & 34.3\,/\,41.4 & 12.1\,/\,15.2 & 29.9\,/\,37.9 & 54.3\,/\,60.9 & 38.3\,/\,39.8 & 34.5\,/\,40.8 & 27.7\,/\,33.7 \\
\quad Historical Utility & 35.4\,/\,41.3 & 34.9\,/\,41.8 & 13.4\,/\,16.6 & 31.2\,/\,38.9 & 54.9\,/\,61.4 & 38.8\,/\,40.1 & 35.2\,/\,41.6 & 28.7\,/\,34.7 \\
\quad Contextual Risk & 38.1\,/\,42.4 & 36.4\,/\,42.7 & 15.3\,/\,18.2 & 33.1\,/\,41.1 & 55.7\,/\,62.1 & 39.4\,/\,40.6 & 37.3\,/\,42.6 & 30.7\,/\,36.1 \\
\rowcolor{t2row}
\quad \textbf{T$^2$-Cache} & \textbf{38.6\,/\,43.1} & \textbf{38.2\,/\,43.4} & \textbf{16.2\,/\,19.4} & \textbf{34.9\,/\,46.4} & \textbf{56.2\,/\,62.7} & \textbf{39.8\,/\,41.0} & \textbf{38.4\,/\,43.3} & \textbf{32.0\,/\,38.1} \\
\specialrule{0.4pt}{1.5pt}{1.5pt}
\quad \textit{vs.\ Search-R1}
& \textit{+6.3\,/\,+6.1}
& \textit{+7.0\,/\,+2.0}
& \textit{+6.1\,/\,+4.8}
& \textit{+8.3\,/\,+9.6}
& \textit{+2.8\,/\,+2.5}
& \textit{+2.0\,/\,+1.6}
& \textit{+6.7\,/\,+4.1}
& \textit{+6.9\,/\,+5.6} \\
\specialrule{\heavyrulewidth}{1.5pt}{0pt}
\end{tabular}
\caption{Exact match (\%) across six QA benchmarks. The 2-set ID Macro averages HotpotQA and 2Wiki; the 4-set MH Macro averages HotpotQA, 2Wiki, MuSiQue, and Bamboogle. Method-native rows use style-matched implementations (with EvolveR frozen). Every numeric cell reports Search-R1 3B\,/\,7B. Bands in Figures~\ref{fig:risk-coverage} and~\ref{fig:bank-scaling} show 95\% CIs over three runs, with five banks per size in Figure~\ref{fig:bank-scaling}.}
\label{tab:main}
\end{table*}

\subsection{Two-Head Selector and Risk-Gated Admission}
Running paired rollouts at test time is too slow and costly, so we train a small
selector to predict $(\overline{\Delta U}_{xm}, H_{xm})$ directly from the query
and candidate card. A standard DeBERTa-v3-small cross-encoder
\citep{he2023debertav3} reads the query concatenated with the five card fields
separated by [SEP] tokens (denoted $\xi_{xm}$) and outputs the [CLS] vector
$h_{xm} = f_{\theta}(\xi_{xm})_{\mathrm{[CLS]}}$. Two linear heads then predict
utility and harm:
\begin{equation}
\hat{\mu}_{xm} = w_u^{\top} h_{xm} + b_u, \qquad
\hat{p}_{xm} = \sigma(w_h^{\top} h_{xm} + b_h). \label{eq:selector}
\end{equation}
Both heads are trained by supervised learning on the paired labels from
Eq.~\eqref{eq:paired-targets}:
{\small
\begin{equation}
\mathcal{L} = \lambda_u\,\mathrm{Huber}(\overline{\Delta U}_{xm},\hat{\mu}_{xm})
            + \lambda_h\,\mathrm{wBCE}(H_{xm},\hat{p}_{xm}), \label{eq:loss}
\end{equation}
}
where Huber loss limits the impact of extreme utility values, and weighted BCE
gives higher weight to rare harm cases. Using a standard encoder keeps our
design focused on the paired labels and the risk-gated admission rule.

Because neural predictions can be overconfident on individual cards, we estimate
safety margins on a separate calibration split. For each calibration query $x$,
we find the worst utility overestimation and the worst harm underestimation
among its top-five candidates $\mathcal{C}_x$, and take their $1 - \alpha$
quantiles ($\alpha = 0.10$):
\begin{equation}
\begin{aligned}
e_x^{U} &= \max_{m \in \mathcal{C}_x}(\hat{\mu}_{xm} - \overline{\Delta U}_{xm})_{+}, \\
e_x^{H} &= \max_{m \in \mathcal{C}_x}(H_{xm} - \hat{p}_{xm})_{+}, \\
q_U &= Q_{1-\alpha}(\{e_x^{U}\}_{x \in \mathcal{D}_{\mathrm{cal}}}), \\
q_H &= Q_{1-\alpha}(\{e_x^{H}\}_{x \in \mathcal{D}_{\mathrm{cal}}}),
\end{aligned}
\label{eq:calibration-residuals}
\end{equation}
where $(z)_{+} = \max(z, 0)$. Subtracting $q_U$ and adding $q_H$ produces a
conservative utility lower bound $L_{xm}^{U}$ and harm upper bound $U_{xm}^{H}$:
\begin{equation}
L_{xm}^{U} = \hat{\mu}_{xm} - q_U, \qquad
U_{xm}^{H} = \min(1, \hat{p}_{xm} + q_H). \label{eq:calibrated-bounds}
\end{equation}
The admission gate then applies separate utility and harm thresholds
$(\kappa, \rho)$. It picks the highest-scoring card that passes both checks, or
abstains if no card passes:
\begin{equation}
\begin{aligned}
\mathcal{E}_x &= \{m : L_{xm}^{U} \ge \kappa,\; U_{xm}^{H} \le \rho\},\\
m_x^{\star} &= \arg\max_{m \in \mathcal{E}_x} L_{xm}^{U} \;\text{ or }\; \varnothing.
\end{aligned}
\label{eq:eligible}
\end{equation}
Note that the gate never refuses to answer a query. It only decides whether to
insert a memory card, which creates a clear trade-off between risk and coverage
\citep{geifman2019selectivenet}. On a separate policy-validation split, we keep
$(\kappa, \rho)$ pairs with $H \le 3\%$ and 45--55\% coverage, and choose the
pair with the highest in-domain (HotpotQA and 2Wiki) Macro EM (breaking ties by
lower harm, then lower coverage). While these split-conformal margins encourage
cautious admission in-domain, they do not guarantee individual outcomes under
distribution shift \citep{angelopoulos2021gentle}.

\subsection{Offline Fitting and Held-Out Inference}
All offline development uses the same BGE top-five shortlist, with paired
rollouts collected for all five candidates ($K_{\mathrm{ret}} = K_{\mathrm{pair}} = 5$).
We split our HotpotQA and 2Wiki development queries into three disjoint subsets.
The fitting split trains the selector weights $\theta$ with gradient descent.
The calibration split estimates the residual margins $(q_U, q_H)$ in
Eq.~\eqref{eq:calibration-residuals} without updating $\theta$. Finally, the
policy-validation split chooses the thresholds $(\kappa, \rho)$.

Held-out testing deploys a read-only procedural cache stored as a frozen
snapshot $\mathcal{V}_v = (\mathcal{M}_v,\allowbreak \theta_v,\allowbreak q_{U,v},\allowbreak q_{H,v},\allowbreak \kappa_v,\allowbreak \rho_v)$.
For each test query, BGE retrieves five candidate cards, the selector scores
them, and the gate in Eqs.~\eqref{eq:calibrated-bounds}--\eqref{eq:eligible}
prepends at most one card to the query before the frozen agent starts searching.
New traces are logged only for future offline refreshes, with no online updates.

\section{Experiments}

\begin{figure}[t]
  \centering
  \includegraphics[width=\columnwidth]{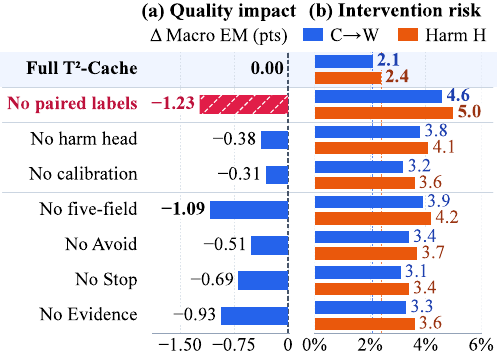}
  \caption{Qwen2.5-3B ablations within 0.5 percentage points of 48.9\% coverage. Removing paired labels causes the largest accuracy loss and risk increase. Removing the harm head or the five-field layout also hurts quality or risk. Additive margins shift the thresholds, so the No-calibration gap reflects the spacing of the search grid.}
  \label{fig:ablation}
\end{figure}

\subsection{Experiment Setup}

\textbf{Datasets and metrics.}
We test on six QA benchmarks covering in-domain (ID) and out-of-domain (OOD)
settings. The two ID multi-hop benchmarks are HotpotQA \citep{yang2018hotpotqa}
and 2WikiMultiHopQA (2Wiki; \citealp{ho2020twowiki}); each is split into 4,000
bank-construction, 2,500 selector-development, and 800 held-out queries. The
four OOD evaluation-only benchmarks include two multi-hop sets, MuSiQue (800;
\citealp{trivedi2022musique}) and Bamboogle (125;
\citealp{press2022compositionality}), and two single-hop sets, TriviaQA (500;
\citealp{joshi2017triviaqa}) and PopQA (500; \citealp{mallen2023popqa}). Bank
construction and selector development use disjoint training subsets of HotpotQA
and 2Wiki, while all official validation/test splits and OOD datasets are used
only for evaluation.

\begin{table}[t]
\centering
\small
\setlength{\tabcolsep}{2.55pt}
\begin{tabular}{@{}lccc@{}}
\toprule
Method & Cov.\,(\%) & C$\to$W\,(\%)\,$\downarrow$ & $H$\,(\%)\,$\downarrow$ \\
\specialrule{0.4pt}{1.5pt}{1.5pt}
\multicolumn{4}{@{}c@{}}{\textit{Method-native experience reuse (3B\,/\,7B)}} \\
\specialrule{0.4pt}{1.5pt}{1.5pt}
Raw Trajectory & 100\,/\,100 & 6.1\,/\,5.5 & 7.2\,/\,6.1 \\
Reflexion~\cite{shinn2023reflexion} & 100\,/\,100 & 5.8\,/\,4.7 & 6.4\,/\,5.2 \\
ExpeL~\cite{zhao2024expel} & 100\,/\,100 & 5.3\,/\,4.5 & 6.1\,/\,5.0 \\
AutoGuide~\cite{fu2024autoguide} & 58.0\,/\,56.5 & 3.5\,/\,3.2 & 4.1\,/\,3.8 \\
AdaMEM~\cite{zhang2026adamem} & 66.0\,/\,63.5 & 3.7\,/\,3.3 & 4.2\,/\,3.9 \\
EvolveR~\cite{wu2025evolver} & 100\,/\,100 & 5.4\,/\,4.1 & 7.2\,/\,4.3 \\
\specialrule{0.4pt}{1.5pt}{1.5pt}
\multicolumn{4}{@{}c@{}}{\textit{Shared T$^2$ cards (3B\,/\,7B)}} \\
\specialrule{0.4pt}{1.5pt}{1.5pt}
Similarity Cards & 48.6\,/\,46.6 & 4.3\,/\,4.4 & 5.6\,/\,5.2 \\
Historical Utility & 48.8\,/\,48.8 & 3.3\,/\,3.1 & 4.8\,/\,4.2 \\
Contextual Risk & 48.4\,/\,47.4 & 2.9\,/\,2.7 & 3.0\,/\,2.8 \\
\multicolumn{1}{@{}>{\columncolor{t2row}[0pt][\tabcolsep]}l}{\textbf{T$^2$-Cache}}
& \cellcolor{t2row}48.9\,/\,48.1 & \cellcolor{t2row}\textbf{2.1\,/\,1.6}
& \multicolumn{1}{>{\columncolor{t2row}[\tabcolsep][0pt]}c@{}}{\textbf{2.4\,/\,2.1}} \\
\bottomrule
\end{tabular}
\caption{Intervention coverage (Cov.), correct-to-wrong rate (C$\to$W), and union-harm rate ($H$) in \% over the four multi-hop datasets (Search-R1 3B\,/\,7B, means over seeds 17, 29, 41). No-memory controls (Search-R1, Strong Prompt) have 0.0\% coverage and no intervention risk.}
\label{tab:risk}
\end{table}

We report exact match (EM), two-set ID Macro EM (HotpotQA and 2Wiki), and our
primary four-set multi-hop Macro EM (adding MuSiQue and Bamboogle). We also
track coverage (the share of queries receiving a card), tool calls, and
generated tokens. For run $s$, the correct-to-wrong and union-harm rates are
\begin{equation}
\mathrm{C{\rightarrow}W}_s =
  \frac{N_{\mathrm{c}\to\mathrm{w}, s}}
       {N_{\mathrm{base\text{-}corr,\,inj}, s}},
\quad
H_s = \frac{N_{\mathrm{harm}, s}}{N_{\mathrm{inj}, s}},
\label{eq:risk-metrics}
\end{equation}
where $\mathrm{C{\rightarrow}W}_s$ is how often an added card flips an otherwise
correct no-card answer to wrong, and $H_s$ is the fraction of injected queries
that trigger any directional-harm event in Eq.~\eqref{eq:harm-event} (events
can overlap). We average each rate over the three runs.

\textbf{Baselines.}
Search-R1 \citep{jin2025searchr1} and Strong Prompt serve as no-memory controls.
We compare against two groups of memory methods. First, method-native baselines
each use their own memory format and selection rule: Raw Trajectory,
Reflexion-style \citep{shinn2023reflexion}, ExpeL-style \citep{zhao2024expel},
AutoGuide-style \citep{fu2024autoguide}, AdaMEM-style \citep{zhang2026adamem},
and frozen EvolveR-style \citep{wu2025evolver}. Second, controlled selectors
share the exact same card bank, top-five shortlist, retriever, checkpoint,
prompt, and search budget: Similarity Cards, Historical Utility, Contextual
Risk, and T$^2$-Cache. Contextual Risk also shares the DeBERTa encoder, paired
labels, and training setup, combining utility and harm into one score
$s_{xm} = \hat{\mu}_{xm} - \gamma \hat{p}_{xm}$ with a single validation-tuned
threshold at matched coverage.

\begin{figure*}[!t]
  \centering
  \includegraphics[width=0.85\textwidth]{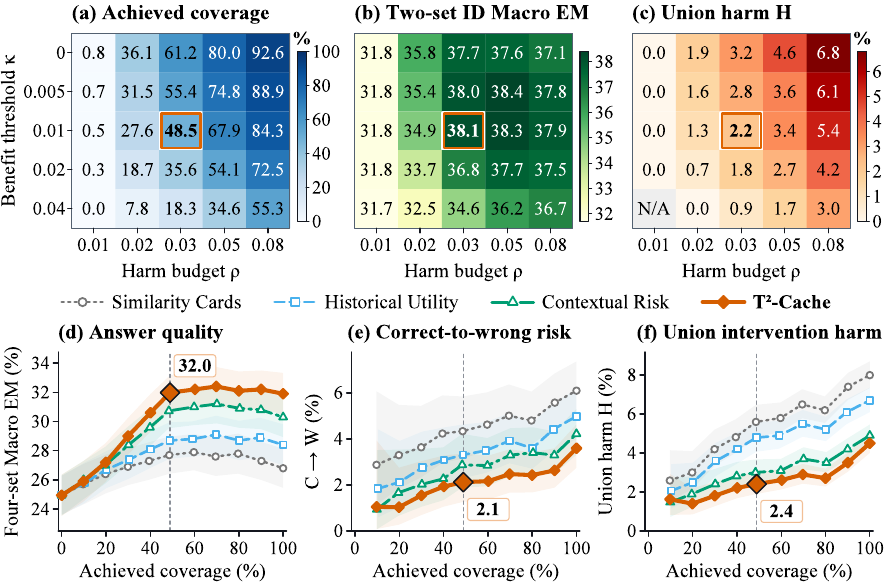}
  \caption{Operating-point selection and held-out coverage analysis on Qwen2.5-3B. Panels (a)--(c) show HotpotQA and 2Wiki policy-validation grids used to choose $(\kappa,\rho)$ (outlined cell: highest ID Macro EM within the coverage and harm limits, then frozen). Panels (d)--(f) show descriptive held-out sweeps on the four multi-hop datasets; the marked point is the frozen operating point.}
  \label{fig:risk-coverage}
\end{figure*}

\textbf{Implementation details.}
Main experiments use frozen Search-R1 Qwen2.5-3B and 7B checkpoints, frozen BGE
retrieval, and a DeBERTa-v3-small selector under a hard cap of 4 search calls
and 2,500 generated tokens per trajectory. All thresholds are
selected on validation data and frozen before testing. Figures~\ref{fig:risk-coverage}(d)--(f)
show descriptive held-out sweeps on the four multi-hop datasets from
Table~\ref{tab:main} without changing threshold selection.

\begin{figure}[t]
  \centering
  \includegraphics[width=\columnwidth]{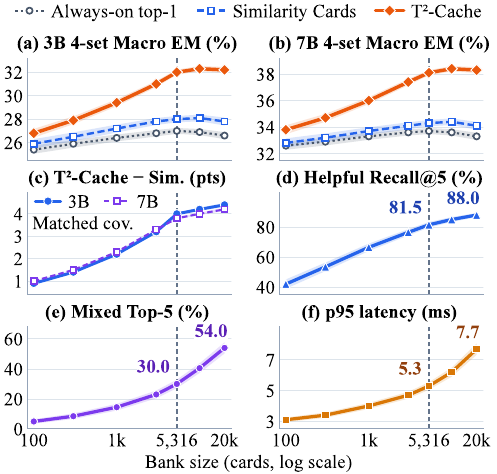}
  \caption{Scaling with nested banks. Helpful Recall@5 is the share of shortlists with a positive-utility, zero-harm card. Mixed-outcome Top-5 is the share with both helpful and harmful cards. The dashed line marks the 5,316-card production bank. At 20k, T$^2$-Cache stays near its peak.}
  \label{fig:bank-scaling}
\end{figure}

\subsection{Overall Performance}
Tables~\ref{tab:main} and~\ref{tab:risk} compare no-memory controls,
method-native baselines, and shared-card selectors. We report each method at its
observed coverage, from 0\% for the no-memory controls to 100\% for
always-on reuse.

\textbf{Gains over no memory and retrieval heuristics.}
Over frozen Search-R1 without memory, T$^2$-Cache lifts four-set multi-hop Macro
EM by +6.9 points on 3B (25.1\% to 32.0\%) and +5.6 points on 7B (32.5\% to
38.1\%). T$^2$-Cache outperforms every method-native baseline as well as
Similarity Cards and Historical Utility. It inserts a card on 48.9\% of 3B
queries and 48.1\% of 7B queries, with union harm of 2.4\% and 2.1\%,
respectively.

\textbf{Separate admission thresholds outperform a single combined score.}
Contextual Risk and T$^2$-Cache share cards, a DeBERTa encoder, paired
labels, and harm predictions. Contextual Risk applies a single
threshold to a combined score, covering 48.4\% of queries on 3B and 47.4\%
on 7B. With separate utility and harm thresholds, T$^2$-Cache gains
+1.26 and +1.99 points in four-set Macro EM over Contextual Risk on 3B
and 7B, respectively.

\textbf{Procedural memory helps multi-hop search much more than single-hop QA.}
Gains are much larger on the four multi-hop datasets than on TriviaQA and PopQA.
This matches the role of procedural cards, which guide multi-step search and
verification rather than memorizing factual answers.

\subsection{Ablation Study}
\label{sec:ablation}
Figure~\ref{fig:ablation} keeps every ablation within 0.5 percentage points of
full coverage (48.9\%), separating selection quality from how often cards are
added.

\textbf{Paired labels provide the main learning signal.}
Training on raw card-only outcomes without subtracting the no-card baseline
causes the largest accuracy drop ($-1.23$ four-set Macro EM) and more than
doubles risk ($\mathrm{C{\rightarrow}W}/H$ rises from 2.1/2.4\% to 4.6/5.0\%).
Directly comparing with-card and without-card trajectories is therefore the
strongest source of supervision.

\textbf{Harm prediction blocks risky cards; additive margins act as shifted
thresholds.}
Removing the harm head at matched coverage pushes $\mathrm{C{\rightarrow}W}/H$
up to 3.8/4.1\%, showing that explicit harm prediction filters out bad cards
instead of simply lowering coverage. For calibration, with weights fixed, the 3B
margins $(0.018, 0.003)$ shift $(\kappa, \rho) = (0.010, 0.030)$ to raw cutoffs
$(0.028, 0.027)$. Without calibration, retuning on the 0.005 grid picks
$(0.030, 0.020)$ and yields $\mathrm{C{\rightarrow}W}/H$ of 3.2/3.6\%. Thus, the
calibration gap in Figure~\ref{fig:ablation} reflects coarse grid spacing rather
than an independent EM gain.

\textbf{Five-field structure makes cards easier to follow.}
Merging all five fields into one unlabeled paragraph while keeping every word
identical (``No five-field card'') loses 1.09 Macro EM. Removing single fields
shows that Evidence matters most ($-0.93$), followed by Stop ($-0.69$) and Avoid
($-0.51$). Clear cues for verification, stopping, and common pitfalls help the
agent follow cards safely.

\subsection{In-Depth Analysis}

\begin{table}[t]
\centering
\small
\renewcommand{\arraystretch}{1.18}
\setlength{\tabcolsep}{1.3pt}
\begin{tabular}{@{}lcccc@{}}
\toprule
\multicolumn{1}{@{}c}{\multirow{2.5}{*}{Acting Agent (+ T$^2$)}} & \multicolumn{3}{c}{$\Delta$ EM ($\uparrow$)}
& Cost ($\downarrow$) \\
\cmidrule(lr){2-4}\cmidrule(lr){5-5}
& ID & OOD & 6-set & Calls\,/\,Tok \\
\midrule
ReAct & $+4.6$ & $+5.8$ & $+4.0$ & $+0.2\,/\,{+}1.2\%$ \\
\rowcolor{t2row}
\textbf{Search-R1 (3B)} & \textbf{+6.7} & \textbf{+7.2} & \textbf{+5.4} & $-0.3\,/\,{-}4.4\%$ \\
\rowcolor{t2row}
\textbf{Search-R1 (7B)} & $+4.1$ & \textbf{+7.2} & $+4.4$ & $-0.3\,/\,{-}3.5\%$ \\
Search-R1 (Llama) & $+4.7$ & $+5.8$ & $+4.0$ & $-0.1\,/\,{-}1.5\%$ \\
\midrule
SAPO~\citep{li2026sapo} & $+2.1$ & $+3.2$ & $+2.2$ & $-0.2\,/\,{-}3.1\%$ \\
AutoRefine~\citep{shi2025autorefine} & $+2.3$ & $+3.8$ & $+2.5$ & $-0.4\,/\,{-}5.3\%$ \\
MultiSearch~\citep{liu2026multisearch} & $+1.6$ & $+2.9$ & $+1.8$ & \textbf{$-$0.9\,/\,$-$7.0\%} \\
MemSearcher~\citep{yuan2025memsearcher} & $+1.5$ & $+2.4$ & $+1.7$ & $-0.4\,/\,{-}6.7\%$ \\
IG-Search~\citep{liang2026igsearch} & $+1.5$ & $+2.7$ & $+1.8$ & $-0.3\,/\,{-}4.1\%$ \\
SD-Search~\citep{ma2026sdsearch} & $+1.4$ & $+2.4$ & $+1.6$ & $-0.3\,/\,{-}4.4\%$ \\
PL-Search~\citep{qian2026plsearch} & $+1.8$ & $+3.0$ & $+2.0$ & $-0.6\,/\,{-}5.2\%$ \\
SIGHT~\citep{zhong2026sight} & $+1.3$ & $+2.2$ & $+1.5$ & $-0.2\,/\,{-}3.7\%$ \\
\bottomrule
\end{tabular}
\caption{Mean changes vs.\ no memory after checkpoint-specific fitting. Shading marks main backbones, bold marks column bests. ID (HotpotQA, 2Wiki), OOD (MuSiQue, Bamboogle), and 6-set average dataset deltas before rounding. Single-hop means span $+0.9$ to $+2.4$. \mbox{Calls are counts, Tok in \%.}}
\label{tab:acting-agent-transfer}
\end{table}

\textbf{Useful memory is concentrated on a subset of queries.}
On HotpotQA and 2Wiki policy validation (Figures~\ref{fig:risk-coverage}(a)--(c)),
$(\kappa, \rho) = (0.01, 0.03)$ reaches the highest two-set ID Macro EM (38.1\%)
within the 45--55\% coverage and 3\% harm limits (48.5\% coverage, 2.2\% harm).
Held-out sweeps (Figures~\ref{fig:risk-coverage}(d)--(f)) show why abstention
helps: accuracy climbs quickly at low coverage and then levels off, while
$\mathrm{C{\rightarrow}W}$ and union harm keep rising. Past this knee, adding
more cards increases risk without matching accuracy gains.

\textbf{T$^2$-Cache improves diverse agents under checkpoint-specific fitting.}
Across all 12 checkpoints in Table~\ref{tab:acting-agent-transfer}, T$^2$-Cache
raises six-set Macro EM by +1.5 to +5.4 points under the same search budget. It
also reduces both tool calls and generated tokens on 11 of 12 agents (ReAct uses
slightly more calls, +0.2, and tokens, +1.2\%), showing that gains come from
better search guidance rather than extra search steps. Each checkpoint receives
its own offline paired rollouts (90,000 runs; 63.6 and 95.2 GPU-hours for 3B and
7B), selector fitting, and calibration, which tests checkpoint-specific
adaptation rather than zero-shot transfer.

\textbf{A large bank makes selection more important than retrieval.}
Figure~\ref{fig:bank-scaling} tracks bank size from 100 to 20,000 cards. Growing
the bank to 5,316 cards raises Helpful Recall@5 from 42.0\% to 81.5\% before
leveling off past 10k. Mixed-outcome Top-5 rises from 30.0\% at 5,316 cards
to 40.5\% at 10k and 54.0\% at 20k, as helpful and harmful cards increasingly
appear in the same shortlist. As near-duplicate cards crowd retrieval, Similarity Cards and
always-on baselines lose accuracy, while T$^2$-Cache stays near its peak (the
5,316-card bank is within 0.3 EM of the 10k peak at 85.5\% of its latency). In
dense banks, telling good cards from harmful ones and abstaining when needed
becomes the \mbox{main bottleneck}.

\section{Limitations and Future Directions}

\textbf{Offline cost and scope.}
Although test-time inference requires no extra rollouts, each checkpoint still
needs its own offline paired fitting. Studying cross-checkpoint
transfer and smaller fitting budgets can help lower this upfront cost. Admitting
at most one card keeps paired utility and harm easy to interpret; future work
should explore multi-card interactions, open-ended tasks beyond verifiable QA,
and using paired utility and harm scores during RL post-training.

\textbf{Risk guarantees and estimator view.}
Our reported $\mathrm{C{\rightarrow}W}$ and $H$ rates aggregate the four
multi-hop benchmarks. Because thresholds are chosen in-domain, they do not offer
formal OOD guarantees, and per-dataset OOD and single-hop risk breakdowns remain
important future checks. Methodologically, $\overline{\Delta U}$ directly
estimates a conditional average treatment effect (CATE) from matched rollouts
without missing-outcome imputation, making it a natural complement to uplift
models and ranking metrics (such as X-learner and AUUC/Qini).

\section{Conclusion}
Retrieving a relevant search procedure solves only half the problem; deciding
when it is safe to use solves the other half. T$^2$-Cache learns both expected
utility and directional harm from twin offline rollouts, then uses a calibrated
dual gate to insert at most one safe card or abstain on a frozen search agent.
It improves six-set Macro EM across all 12 search agents and reduces both
tool calls and generated tokens on 11 of them. As procedural memory banks grow larger, reliable gains depend
less on retrieving more candidates and more on careful, risk-aware admission.

\section*{Ethical Statement}

We use only public QA datasets. AI tools were used solely for language editing and presentation refinement; all technical content, experiments, analyses, and references were verified by the authors.

\section*{Acknowledgments}
This research work is supported by the China Postdoctoral Science Foundation under Grant Number 2026M804742, the Science and Technology Program of Inner Mongolia Autonomous Region under Grant Number \mbox{2026CXHZ0021-2}, and the Fundamental Research Funds for the Central \mbox{Universities}.

\bibliography{references}

\begin{thebibliography}{43}
\providecommand{\natexlab}[1]{#1}

\bibitem[{Angelopoulos and Bates(2021)}]{angelopoulos2021gentle}
Angelopoulos, A.~N.; and Bates, S. 2021.
\newblock A Gentle Introduction to Conformal Prediction and Distribution-Free
  Uncertainty Quantification.
\newblock arXiv:2107.07511.

\bibitem[{Chen et~al.(2026)Chen, Zhang, Tong, Guo, Xiao, and
  Zhuang}]{chen2026d2c}
Chen, X.; Zhang, F.; Tong, Y.; Guo, W.; Xiao, Y.; and Zhuang, F. 2026.
\newblock {D2C-Routing}: Dimension-to-Composition Evidence Routing for
  Mixed-Origin {AI}-Generated Text Detection.
\newblock In \emph{Findings of the Association for Computational Linguistics:
  {EMNLP} 2026}, 22535--22551.

\bibitem[{Fang et~al.(2026)Fang, Liang, Wang, Wu, Qiao, Xie, Huang, Chen, and
  Zhang}]{fang2026memp}
Fang, R.; Liang, Y.; Wang, X.; Wu, J.; Qiao, S.; Xie, P.; Huang, F.; Chen, H.;
  and Zhang, N. 2026.
\newblock Memp: Exploring Agent Procedural Memory.
\newblock In \emph{Findings of the Association for Computational Linguistics:
  ACL 2026}, 17490--17502. Association for Computational Linguistics.

\bibitem[{Feng et~al.(2026)Feng, Ye, Luo, Xu, Xu, Zhang, Hua, Xie, Yang, Liu,
  and You}]{feng2026expgraph}
Feng, T.; Ye, C.; Luo, T.; Xu, J.; Xu, X.; Zhang, H.; Hua, Z.; Xie, Y.; Yang,
  S.; Liu, G.; and You, J. 2026.
\newblock ExpGraph: Model-Agnostic Experience Learning with Graph-Structured
  Memory for LLM Agents.
\newblock arXiv:2605.30712.

\bibitem[{Forouzandeh et~al.(2026)Forouzandeh, Peng, Moradi, Yu, and
  Jalili}]{forouzandeh2026macla}
Forouzandeh, S.; Peng, W.; Moradi, P.; Yu, X.; and Jalili, M. 2026.
\newblock Learning Hierarchical Procedural Memory for LLM Agents through
  Bayesian Selection and Contrastive Refinement.
\newblock In \emph{Proceedings of the 25th International Conference on
  Autonomous Agents and Multiagent Systems}. Paphos, Cyprus: IFAAMAS.

\bibitem[{Fu et~al.(2024)Fu, Kim, Kim, Sohn, Logeswaran, Bae, and
  Lee}]{fu2024autoguide}
Fu, Y.; Kim, D.-K.; Kim, J.; Sohn, S.; Logeswaran, L.; Bae, K.; and Lee, H.
  2024.
\newblock AutoGuide: Automated Generation and Selection of Context-Aware
  Guidelines for Large Language Model Agents.
\newblock arXiv:2403.08978.

\bibitem[{Geifman and El-Yaniv(2019)}]{geifman2019selectivenet}
Geifman, Y.; and El-Yaniv, R. 2019.
\newblock {SelectiveNet}: A Deep Neural Network with an Integrated Reject
  Option.
\newblock In \emph{Proceedings of the 36th International Conference on Machine
  Learning}, volume~97 of \emph{Proceedings of Machine Learning Research},
  2151--2159. PMLR.

\bibitem[{He, Gao, and Chen(2023)}]{he2023debertav3}
He, P.; Gao, J.; and Chen, W. 2023.
\newblock {DeBERTaV3}: Improving {DeBERTa} using {ELECTRA}-Style Pre-Training
  with Gradient-Disentangled Embedding Sharing.
\newblock In \emph{International Conference on Learning Representations}.

\bibitem[{Ho et~al.(2020)Ho, Nguyen, Sugawara, and Aizawa}]{ho2020twowiki}
Ho, X.; Nguyen, A.-K.~D.; Sugawara, S.; and Aizawa, A. 2020.
\newblock Constructing A Multi-hop QA Dataset for Comprehensive Evaluation of
  Reasoning Steps.
\newblock In \emph{Proceedings of COLING}.

\bibitem[{Hou et~al.(2026)Hou, Tong, Chen, Guo, and Zhuang}]{hou2026structure}
Hou, X.; Tong, Y.; Chen, W.; Guo, W.; and Zhuang, F. 2026.
\newblock Structure Matters Semantic-Structural Dual-Path Arbitration for Named
  Entity Recognition with {LLMs}.
\newblock In \emph{Findings of the Association for Computational Linguistics:
  {EMNLP} 2026}, 26795--26812.

\bibitem[{Iscan(2026)}]{iscan2026rscbmc}
Iscan, M. 2026.
\newblock Learning When to Remember: Risk-Sensitive Contextual Bandits for
  Abstention-Aware Memory Retrieval in LLM-Based Coding Agents.
\newblock arXiv:2604.27283.

\bibitem[{Jin et~al.(2025)Jin, Zeng, Yue, Wang, Zamani, and
  Han}]{jin2025searchr1}
Jin, B.; Zeng, H.; Yue, Z.; Wang, D.; Zamani, H.; and Han, J. 2025.
\newblock Search-R1: Training LLMs to Reason and Leverage Search Engines with
  Reinforcement Learning.
\newblock arXiv:2503.09516.

\bibitem[{Joshi et~al.(2017)Joshi, Choi, Weld, and
  Zettlemoyer}]{joshi2017triviaqa}
Joshi, M.; Choi, E.; Weld, D.; and Zettlemoyer, L. 2017.
\newblock TriviaQA: A Large Scale Distantly Supervised Challenge Dataset for
  Reading Comprehension.
\newblock In \emph{Proceedings of the 55th Annual Meeting of the Association
  for Computational Linguistics}, 1601--1611.

\bibitem[{Li et~al.(2026{\natexlab{a}})Li, Chen, Xu, Jin, Wu, Wang, Yuan, and
  Wang}]{li2026sapo}
Li, J.; Chen, D.; Xu, Z.; Jin, Y.; Wu, J.; Wang, C.; Yuan, X.; and Wang, Y.
  2026{\natexlab{a}}.
\newblock Improving Search Agent with One Line of Code.
\newblock arXiv:2603.10069.

\bibitem[{Li et~al.(2025)Li, Dong, Jin, Zhang, Zhou, Zhu, Zhang, and
  Dou}]{li2025searcho1}
Li, X.; Dong, G.; Jin, J.; Zhang, Y.; Zhou, Y.; Zhu, Y.; Zhang, P.; and Dou, Z.
  2025.
\newblock Search-o1: Agentic Search-Enhanced Large Reasoning Models.
\newblock arXiv:2501.05366.

\bibitem[{Li et~al.(2026{\natexlab{b}})Li, Li, Bao, Ma, Wang, Liu, and
  Feng}]{li2026skillgraph}
Li, X.; Li, M.; Bao, K.; Ma, Y.; Wang, W.; Liu, D.; and Feng, F.
  2026{\natexlab{b}}.
\newblock SkillGraph: Skill-Augmented Reinforcement Learning for Agents via
  Evolving Skill Graphs.
\newblock arXiv:2605.12039.

\bibitem[{Liang et~al.(2026)Liang, Ma, Chen, Qian, Dai, Mao, Zhang, Lei, and
  Ou}]{liang2026igsearch}
Liang, Z.; Ma, Y.; Chen, B.; Qian, Z.; Dai, H.; Mao, L.; Zhang, X.; Lei, C.;
  and Ou, W. 2026.
\newblock IG-Search: Step-Level Information Gain Rewards for Search-Augmented
  Reasoning.
\newblock arXiv:2604.15148.

\bibitem[{Liu et~al.(2026)Liu, Mao, Tan, Shen, Yi, Wu, and
  Wang}]{liu2026multisearch}
Liu, J.; Mao, W.; Tan, J.; Shen, C.; Yi, L.; Wu, J.; and Wang, X. 2026.
\newblock Scaling Retrieval-Augmented Reasoning with Parallel Search and
  Explicit Merging.
\newblock arXiv:2605.13534.

\bibitem[{Ma et~al.(2026)Ma, Liang, Chen, Qian, Dai, Mao, Zhang, Lei, and
  Ou}]{ma2026sdsearch}
Ma, Y.; Liang, Z.; Chen, B.; Qian, Z.; Dai, H.; Mao, L.; Zhang, X.; Lei, C.;
  and Ou, W. 2026.
\newblock SD-Search: On-Policy Hindsight Self-Distillation for Search-Augmented
  Reasoning.
\newblock arXiv:2605.18299.

\bibitem[{Mallen et~al.(2023)Mallen, Asai, Zhong, Das, Khashabi, and
  Hajishirzi}]{mallen2023popqa}
Mallen, A.~T.; Asai, A.; Zhong, V.; Das, R.; Khashabi, D.; and Hajishirzi, H.
  2023.
\newblock When Not to Trust Language Models: Investigating Effectiveness of
  Parametric and Non-Parametric Memories.
\newblock In \emph{Proceedings of the 61st Annual Meeting of the Association
  for Computational Linguistics}, 9802--9822.

\bibitem[{Mi et~al.(2026)Mi, Ma, Yang, Li, Wang, Zhang, and
  Wang}]{mi2026skillpro}
Mi, Q.; Ma, Z.; Yang, M.; Li, H.; Wang, Y.; Zhang, H.; and Wang, J. 2026.
\newblock Skill-Pro: Learning Reusable Skills from Experience via
  Non-Parametric PPO for LLM Agents.
\newblock arXiv:2602.01869.

\bibitem[{Ouyang et~al.(2026)Ouyang, Yan, Hsu, Chen, Jiang, Wang, Han, Le,
  Daruki, Tang, Tirumalashetty, Lee, Rofouei, Lin, Han, Lee, and
  Pfister}]{ouyang2026reasoningbank}
Ouyang, S.; Yan, J.; Hsu, I.-H.; Chen, Y.; Jiang, K.; Wang, Z.; Han, R.; Le,
  L.~T.; Daruki, S.; Tang, X.; Tirumalashetty, V.; Lee, G.; Rofouei, M.; Lin,
  H.; Han, J.; Lee, C.-Y.; and Pfister, T. 2026.
\newblock ReasoningBank: Scaling Agent Self-Evolving with Reasoning Memory.
\newblock In \emph{International Conference on Learning Representations}.

\bibitem[{Press et~al.(2022)Press, Zhang, Min, Schmidt, Smith, and
  Lewis}]{press2022compositionality}
Press, O.; Zhang, M.; Min, S.; Schmidt, L.; Smith, N.~A.; and Lewis, M. 2022.
\newblock Measuring and Narrowing the Compositionality Gap in Language Models.
\newblock arXiv:2210.03350.

\bibitem[{Qian et~al.(2026)Qian, Liang, Ma, Chen, Dai, Ji, Lei, Ou, Sun, and
  Hou}]{qian2026plsearch}
Qian, Z.; Liang, Z.; Ma, Y.; Chen, B.; Dai, H.; Ji, J.; Lei, C.; Ou, W.; Sun,
  X.; and Hou, Q. 2026.
\newblock Plan Before Search: Search Agents Need Plan.
\newblock arXiv:2605.28354.

\bibitem[{Shi et~al.(2025)Shi, Li, Wu, Liu, Fang, Cai, Zhang, and
  Wang}]{shi2025autorefine}
Shi, Y.; Li, S.; Wu, C.; Liu, Z.; Fang, J.; Cai, H.; Zhang, A.; and Wang, X.
  2025.
\newblock Search and Refine During Think: Facilitating Knowledge Refinement for
  Improved Retrieval-Augmented Reasoning.
\newblock arXiv:2505.11277.

\bibitem[{Shinn et~al.(2023)Shinn, Cassano, Gopinath, Narasimhan, and
  Yao}]{shinn2023reflexion}
Shinn, N.; Cassano, F.; Gopinath, A.; Narasimhan, K.; and Yao, S. 2023.
\newblock Reflexion: Language Agents with Verbal Reinforcement Learning.
\newblock In \emph{Advances in Neural Information Processing Systems},
  volume~36.

\bibitem[{Srivastava(2026)}]{srivastava2026cmi}
Srivastava, S.~S. 2026.
\newblock Causal Intervention-Based Memory Selection for Long-Horizon LLM
  Agents.
\newblock arXiv:2605.17641.

\bibitem[{Trivedi et~al.(2022)Trivedi, Balasubramanian, Khot, and
  Sabharwal}]{trivedi2022musique}
Trivedi, H.; Balasubramanian, N.; Khot, T.; and Sabharwal, A. 2022.
\newblock MuSiQue: Multihop Questions via Single-hop Question Composition.
\newblock \emph{Transactions of the Association for Computational Linguistics},
  10: 539--554.

\bibitem[{Trivedi et~al.(2023)Trivedi, Balasubramanian, Khot, and
  Sabharwal}]{trivedi2023ircot}
Trivedi, H.; Balasubramanian, N.; Khot, T.; and Sabharwal, A. 2023.
\newblock Interleaving Retrieval with Chain-of-Thought Reasoning for
  Knowledge-Intensive Multi-Step Questions.
\newblock In \emph{Proceedings of the 61st Annual Meeting of the Association
  for Computational Linguistics (Volume 1: Long Papers)}, 10014--10037.

\bibitem[{Wang et~al.(2025)Wang, Mao, Fried, and Neubig}]{wang2025awm}
Wang, Z.~Z.; Mao, J.; Fried, D.; and Neubig, G. 2025.
\newblock Agent Workflow Memory.
\newblock In \emph{Proceedings of the 42nd International Conference on Machine
  Learning}, volume 267 of \emph{Proceedings of Machine Learning Research},
  63897--63911.

\bibitem[{Wu et~al.(2025)Wu, Wang, Mei, Cai, Fu, Yang, Wen, Yang, Shen, Wang,
  and Shi}]{wu2025evolver}
Wu, R.; Wang, X.; Mei, J.; Cai, P.; Fu, D.; Yang, C.; Wen, L.; Yang, X.; Shen,
  Y.; Wang, Y.; and Shi, B. 2025.
\newblock EvolveR: Self-Evolving LLM Agents through an Experience-Driven
  Lifecycle.
\newblock arXiv:2510.16079.

\bibitem[{Xiao et~al.(2024)Xiao, Liu, Zhang, Muennighoff, Lian, and
  Nie}]{xiao2024cpack}
Xiao, S.; Liu, Z.; Zhang, P.; Muennighoff, N.; Lian, D.; and Nie, J.-Y. 2024.
\newblock {C-Pack}: Packed Resources For General Chinese Embeddings.
\newblock In \emph{Proceedings of the 47th International ACM SIGIR Conference
  on Research and Development in Information Retrieval}, 641--649. ACM.

\bibitem[{Xiong et~al.(2026)Xiong, Lin, Xie, He, Liu, Tang, Lakkaraju, and
  Xiang}]{xiong2025memorymanagement}
Xiong, Z.; Lin, Y.; Xie, W.; He, P.; Liu, Z.; Tang, J.; Lakkaraju, H.; and
  Xiang, Z. 2026.
\newblock How Memory Management Impacts LLM Agents: An Empirical Study of
  Experience-Following Behavior.
\newblock In \emph{Proceedings of the 64th Annual Meeting of the Association
  for Computational Linguistics (Volume 1: Long Papers)}, 623--645.

\bibitem[{Yan et~al.(2026)Yan, Yang, Huang, Nie, Ding, Li, Ma, Bi, Kersting,
  Pan, Schuetze, Tresp, and Ma}]{yan2026memoryr1}
Yan, S.; Yang, X.; Huang, Z.; Nie, E.; Ding, Z.; Li, Z.; Ma, X.; Bi, J.;
  Kersting, K.; Pan, J.~Z.; Schuetze, H.; Tresp, V.; and Ma, Y. 2026.
\newblock Memory-R1: Enhancing Large Language Model Agents to Manage and
  Utilize Memories via Reinforcement Learning.
\newblock In \emph{Proceedings of the 64th Annual Meeting of the Association
  for Computational Linguistics}, 12805--12825.

\bibitem[{Yang et~al.(2025)Yang, Yang, Zhang, Hui, Zheng, Yu, Li, Liu, Huang,
  Wei, Lin, Yang, Tu, Zhang, Yang, Yang, Zhou, Lin, Dang, Lu, Bao, Yang, Yu,
  Li, Xue, Zhang, Zhu, Men, Lin, Li, Tang, Xia, Ren, Ren, Fan, Su, Zhang, Wan,
  Liu, Cui, Zhang, and Qiu}]{qwen2025qwen25}
Yang, A.; Yang, B.; Zhang, B.; Hui, B.; Zheng, B.; Yu, B.; Li, C.; Liu, D.;
  Huang, F.; Wei, H.; Lin, H.; Yang, J.; Tu, J.; Zhang, J.; Yang, J.; Yang, J.;
  Zhou, J.; Lin, J.; Dang, K.; Lu, K.; Bao, K.; Yang, K.; Yu, L.; Li, M.; Xue,
  M.; Zhang, P.; Zhu, Q.; Men, R.; Lin, R.; Li, T.; Tang, T.; Xia, T.; Ren, X.;
  Ren, X.; Fan, Y.; Su, Y.; Zhang, Y.; Wan, Y.; Liu, Y.; Cui, Z.; Zhang, Z.;
  and Qiu, Z. 2025.
\newblock Qwen2.5 Technical Report.
\newblock arXiv:2412.15115.

\bibitem[{Yang et~al.(2018)Yang, Qi, Zhang, Bengio, Cohen, Salakhutdinov, and
  Manning}]{yang2018hotpotqa}
Yang, Z.; Qi, P.; Zhang, S.; Bengio, Y.; Cohen, W.~W.; Salakhutdinov, R.; and
  Manning, C.~D. 2018.
\newblock HotpotQA: A Dataset for Diverse, Explainable Multi-hop Question
  Answering.
\newblock In \emph{Proceedings of EMNLP}.

\bibitem[{Yao et~al.(2023)Yao, Zhao, Yu, Du, Shafran, Narasimhan, and
  Cao}]{yao2023react}
Yao, S.; Zhao, J.; Yu, D.; Du, N.; Shafran, I.; Narasimhan, K.; and Cao, Y.
  2023.
\newblock ReAct: Synergizing Reasoning and Acting in Language Models.
\newblock In \emph{International Conference on Learning Representations}.

\bibitem[{Yuan et~al.(2025)Yuan, Lou, Li, Chen, Lu, Lin, Sun, Zhang, and
  Han}]{yuan2025memsearcher}
Yuan, Q.; Lou, J.; Li, Z.; Chen, J.; Lu, Y.; Lin, H.; Sun, L.; Zhang, D.; and
  Han, X. 2025.
\newblock MemSearcher: Training LLMs to Reason, Search and Manage Memory via
  End-to-End Reinforcement Learning.
\newblock arXiv:2511.02805.

\bibitem[{Zhang et~al.(2026{\natexlab{a}})Zhang, Wang, Zhou, Liao, Feng, Li,
  Zheng, Zhang, Wen, Li, Xiong, Qi, Tang, and Wen}]{zhang2026memrl}
Zhang, S.; Wang, J.; Zhou, R.; Liao, J.; Feng, Y.; Li, Z.; Zheng, Y.; Zhang,
  W.; Wen, Y.; Li, Z.; Xiong, F.; Qi, Y.; Tang, B.; and Wen, M.
  2026{\natexlab{a}}.
\newblock {MemRL}: Self-Evolving Agents via Runtime Reinforcement Learning on
  Episodic Memory.
\newblock arXiv:2601.03192.

\bibitem[{Zhang et~al.(2026{\natexlab{b}})Zhang, Li, Payani, and
  Wang}]{zhang2026adamem}
Zhang, Y.; Li, Y.; Payani, A.; and Wang, L. 2026{\natexlab{b}}.
\newblock AdaMEM: Test-Time Adaptive Memory for Language Agents.
\newblock arXiv:2606.05684.

\bibitem[{Zhang et~al.(2024)Zhang, Bo, Ma, Li, Chen, Dai, Zhu, Dong, and
  Wen}]{zhang2024memorysurvey}
Zhang, Z.; Bo, X.; Ma, C.; Li, R.; Chen, X.; Dai, Q.; Zhu, J.; Dong, Z.; and
  Wen, J.-R. 2024.
\newblock A Survey on the Memory Mechanism of Large Language Model based
  Agents.
\newblock arXiv:2404.13501.

\bibitem[{Zhao et~al.(2024)Zhao, Huang, Xu, Lin, Liu, and
  Huang}]{zhao2024expel}
Zhao, A.; Huang, D.; Xu, Q.; Lin, M.; Liu, Y.-J.; and Huang, G. 2024.
\newblock ExpeL: LLM Agents Are Experiential Learners.
\newblock In \emph{Proceedings of the AAAI Conference on Artificial
  Intelligence}, volume~38, 19632--19642.

\bibitem[{Zhong et~al.(2026)Zhong, Yang, Wu, Liu, Yao, and
  Kuang}]{zhong2026sight}
Zhong, W.; Yang, J.; Wu, Y.; Liu, Y.; Yao, J.; and Kuang, K. 2026.
\newblock SIGHT: Reinforcement Learning with Self-Evidence and Information-Gain
  Diverse Branching for Search Agent.
\newblock arXiv:2602.11551.

\end{thebibliography}
\clearpage
\appendix
\raggedbottom

\onecolumn
\begingroup
\newcommand{\apptext}{\fontsize{9.1}{10.15}\selectfont}
\apptext
\def\UrlFont{\small\rmfamily}
\setlength{\tabcolsep}{3pt}
\setlength{\parindent}{1em}
\setlength{\abovedisplayskip}{4pt}
\setlength{\belowdisplayskip}{4pt}
\captionsetup{font=small,labelfont=bf,skip=4pt}
\captionsetup[table]{position=top}
\captionsetup[figure]{position=bottom}
\newenvironment{appblock}[3]{%
  \par\addvspace{5pt}\noindent\begin{minipage}{\linewidth}\centering
  \setlength{\tabcolsep}{#3pt}\fontsize{#1}{#2}\selectfont
}{\end{minipage}\par\addvspace{5pt}}
\lstset{basicstyle=\sffamily\fontsize{8.05}{8.7}\selectfont,aboveskip=3pt,belowskip=3pt,backgroundcolor=\color[gray]{.97}}

\section{Memory Construction, Data Isolation, and Label Scope}
\label{app:memory_construction}
\par\noindent\begin{minipage}[t]{0.457\linewidth}\vspace{0pt}\apptext
\subsection{Data roles and query isolation}
Bank construction and selector development use mutually disjoint queries from the official HotpotQA and 2Wiki training splits. Each 2,500-query selector-development pool is divided 60/20/20 into selector fitting, residual calibration, and policy validation. All evaluation queries are held out from these stages.
\begin{appblock}{8.25}{9.6}{7.4}
\captionof{table}{Data roles and split sizes.}
\resizebox{\linewidth}{!}{%
\begin{tabular}{lrrrr}
\toprule
\rowcolor[gray]{.91}
Dataset & Bank & Fit & Calibration & Policy validation \\
\midrule
HotpotQA & 4,000 & 1,500 & 500 & 500 \\
2Wiki & 4,000 & 1,500 & 500 & 500 \\
\midrule
Dataset & \multicolumn{3}{c}{Held-out evaluation} & Role \\
\midrule
HotpotQA & \multicolumn{3}{c}{800} & ID multi-hop \\
2Wiki & \multicolumn{3}{c}{800} & ID multi-hop \\
MuSiQue & \multicolumn{3}{c}{800} & OOD multi-hop \\
Bamboogle & \multicolumn{3}{c}{125} & OOD multi-hop \\
TriviaQA & \multicolumn{3}{c}{500} & OOD single-hop \\
PopQA & \multicolumn{3}{c}{500} & OOD single-hop \\
\bottomrule
\end{tabular}}
\end{appblock}

\subsection{Verified-trajectory contract}
A trajectory is eligible for card writing only when its tool trace is complete and reproducible under the recorded acting checkpoint, search index, prompt, call budget, token budget, and decoding configuration. A successful trajectory must produce a normalized exact-match answer and retrieve the required support when support annotations are available. A failed trajectory may be used only when the failure can be assigned to a concrete procedural error, such as missing one entity, reversing a relation, transferring evidence across entities, stopping before all support is collected, or violating the tool schema. Unresolved infrastructure errors, empty traces, and failures without an actionable diagnosis are excluded.
\end{minipage}\hfill%
\begin{minipage}[t]{0.522\linewidth}\vspace{0pt}\apptext
\subsection{Memory-writer prompt}
A frozen Qwen2.5-7B-Instruct writer converts verified trajectories into five-field cards. The writer receives the task-independent diagnosis and a sanitized trace summary, not the gold answer string. The recorded prompt is:

\begin{lstlisting}
SYSTEM:
You convert verified search-agent trajectories into reusable procedural
memory. Write a general procedure, not a solution to the source query.
Do not copy source entities, answer strings, document titles, URLs,
exact dates, or other facts that would reveal the original example.

Return exactly one JSON object with five string fields:
Trigger: When this procedure applies. Describe the structural pattern.
Action: The ordered search and verification steps to perform.
Avoid: A concrete shortcut or failure pattern that must be avoided.
Stop: An observable condition for ending the search.
Evidence: The evidence that must be collected before answering.

\end{lstlisting}
\begin{lstlisting}
Requirements:
- Each field must be non-empty and operational.
- Use task-independent language and role descriptions such as
  "first entity", "bridge entity", or "target relation".
- Preserve relation direction, entity scope, temporal constraints,
  and evidence requirements from the verified diagnosis.
- Do not include the final answer or any source-specific fact.
- If the trajectory does not support a reusable procedure, output REJECT.
\end{lstlisting}

\subsection{Card acceptance, sanitization, and deduplication}
The following deterministic checks are applied before a card enters the versioned bank.

\begin{enumerate}
\item \textbf{Schema completeness.} All five fields must be present, non-empty, and parseable.
\item \textbf{Source-fact removal.} Exact and normalized matches to source entities, answer aliases, URLs, and document titles are removed; a card is rejected when the remaining text is no longer actionable.
\item \textbf{Operationality.} Action must contain an ordered procedure, Stop must state a checkable completion condition, and Evidence must specify required support.
\item \textbf{Consistency.} The card may not recommend a step contradicted by the verified trajectory or diagnosis.
\item \textbf{Near-duplicate control.} Cards in the same procedural family are merged when their normalized sentence-embedding cosine similarity exceeds 0.92 and they share the same Trigger--Action--Stop structure.
\item \textbf{Versioning.} Accepted cards retain the writer version, source-query group, run identifier, and filter decisions in the bank metadata; these fields are not shown to the acting agent.
\end{enumerate}
\end{minipage}\par
\subsection{Five-field procedural-card example}
For a comparison query that asks for an attribute of two entities, a reusable card is:
\begin{appblock}{8.6}{10.2}{3}
\captionof{table}{Field-by-field procedural-card example.}
\begin{tabularx}{\linewidth}{>{\bfseries}lX}
\toprule
Trigger & The query compares the same attribute across two entities and requires evidence for both. \\
Action & Search each entity independently, identify the requested attribute for each, and compare only after both evidence chains are complete. \\
Avoid & Do not reuse a passage, date, or relation found for one entity as evidence for the other. \\
Stop & Stop only after one supported value is available for each entity and the comparison direction has been checked. \\
Evidence & Retain at least one passage for each entity that directly supports the compared attribute. \\
\bottomrule
\end{tabularx}
\end{appblock}
The card can repair a trajectory that stops after solving only one entity. It receives lower utility and positive harm when it instead induces premature stopping, reverses the comparison, or introduces a new protocol violation.

\clearpage
\par\noindent\begin{minipage}[t]{0.485\linewidth}\vspace{0pt}\apptext
\subsection{Label and metric implementation}
\begin{appblock}{8.25}{9.6}{2}
\captionof{table}{Label and metric scope. ``Standard QA'' denotes lowercasing, punctuation and article removal, whitespace normalization, and the maximum score over available gold aliases.}
\resizebox{\linewidth}{!}{%
\begin{tabular}{llll}
\toprule
\rowcolor[gray]{.91}
Dataset & EM/F1 normalization & Support in fitting & Support unit \\
\midrule
HQA & Standard QA & Yes & Paragraph \\
2Wiki & Standard QA & Yes & Paragraph \\
MuSiQue & Standard QA & No; held-out only & -- \\
Bamboogle & Standard QA & No; held-out only & -- \\
TriviaQA & Standard QA & No; held-out only & -- \\
PopQA & Standard QA & No; held-out only & -- \\
\bottomrule
\end{tabular}}
\end{appblock}
\subsection{Tool-protocol violation detector}
\label{app:protocol_detector}
The binary detector $V(T)$ is implemented from the structured tool log rather than an LLM judge. A run is marked as violating the protocol when any of the following occurs: (i) the tool-call payload cannot be parsed; (ii) the requested tool is outside the allowlist; (iii) a required argument is missing or has the wrong type; (iv) the agent issues a tool call after emitting its final answer; or (v) the run exceeds the shared four-call budget. The detector is applied identically to card and no-card runs.
\begin{appblock}{8.25}{9.6}{3.6}
\captionof{table}{Protocol detection on 500 manually labeled traces.}
\resizebox{\linewidth}{!}{%
\begin{tabular}{rrrrrr}
\toprule
\rowcolor[gray]{.91}
\shortstack{Manual\\positives} & \shortstack{True\\positives} & \shortstack{False\\positives} & \shortstack{False\\negatives} & Precision & Recall \\
\midrule
50 & 48 & 1 & 2 & 98.0\% & 96.0\% \\
\bottomrule
\end{tabular}}
\end{appblock}
\end{minipage}\hfill%
\begin{minipage}[t]{0.485\linewidth}\vspace{0pt}\apptext
\section{Selector Training, Calibration, and Sensitivity}
\label{app:calibration}

\subsection{Paired fitting contract}
BGE retrieves five cards per query. Selectors that share the bank use the same five candidates for each query. In each of three runs per query, the agent evaluates each card once. All five candidates share the same no-card rollout within a run. Thus the two trajectories differ only in whether the candidate card is shown.

\subsection{Selector configuration}
\begin{appblock}{8.25}{9.6}{1.8}
\captionof{table}{Selector optimization configuration. The positive-class weight is computed from the fitting-set harm prevalence.}
\resizebox{\linewidth}{!}{%
\begin{tabular}{ll@{\hspace{7pt}}ll}
\toprule
\rowcolor[gray]{.91}
Encoder & DeBERTa-v3-small & Maximum length & 512 \\
Optimizer & AdamW & Learning rate & $2\times10^{-5}$ \\
Epochs & 5 & Batch size & 32 query--card pairs \\
Weight decay & 0.01 & Warmup & 10\% of steps \\
Utility loss & Huber, $\delta=1.0$ & Harm loss & weighted BCE \\
$\lambda_u,\lambda_h$ & 1.0, 1.0 & Default $w_+$ & 12.5 \\
Gradient clipping & 1.0 & Threshold selection & policy validation \\
\bottomrule
\end{tabular}}
\end{appblock}
The default harm prevalence is 7.4\%, yielding a negative-to-positive
class-ratio weight
\[
w_+=\frac{1-\pi_H}{\pi_H}\approx 12.5.
\]
The selector is trained for a fixed five epochs. Policy-validation
queries are used only after residual calibration to select the admission
thresholds; they are not used for gradient updates or epoch selection.
\end{minipage}\par
\medskip\par\noindent\begin{minipage}[t]{0.485\linewidth}\vspace{0pt}\apptext
\subsection{Residual calibration}
Let $\mathcal C_x$ be the top-five shortlist for calibration query $x$. The query-level residuals are
\[
e_x^U=\max_{m\in\mathcal C_x}(\hat\mu_{xm}-\Delta U_{xm})_+,
\]
\[
e_x^H=\max_{m\in\mathcal C_x}(H_{xm}-\hat p_{xm})_+.
\]
With $n_{\mathrm{cal}}$ calibration queries, the finite-sample quantile uses the order statistic at rank
\[
k=\left\lceil (n_{\mathrm{cal}}+1)(1-\alpha)\right\rceil,
\qquad \alpha=0.10.
\]
The resulting margins form $L^U_{xm}=\hat\mu_{xm}-q_U$ and $U^H_{xm}=\min(1,\hat p_{xm}+q_H)$. Calibration is performed separately for each acting checkpoint. These margins are shortlist-level empirical adjustments on the source distribution, not per-query guarantees under distribution shift.
\end{minipage}\hfill%
\begin{minipage}[t]{0.485\linewidth}\vspace{0pt}\apptext
\subsection{Operating-point selection and coverage target}
Candidate $(\kappa,\rho)$ pairs are evaluated only on the train-derived HotpotQA--2Wiki policy-validation split. We first keep settings with union harm $H\leq3\%$ and 45--55\% coverage. This range forces every method to intervene on a substantial but non-trivial fraction of queries and prevents low measured risk from being obtained by almost never using memory. Among feasible settings, the selected point maximizes two-set ID Macro EM, with lower harm and then lower coverage as tie-breakers. The thresholds are frozen before held-out evaluation.
\begin{appblock}{8.25}{9.6}{2}
\captionof{table}{Main-checkpoint operating settings.}
\resizebox{\linewidth}{!}{%
\begin{tabular}{lrrrrr}
\toprule
\rowcolor[gray]{.91}
Acting checkpoint & $\alpha$ & $\kappa$ & $\rho$ & Validation coverage & Validation $H$ \\
\midrule
Search-R1 Qwen2.5-3B & 0.10 & 0.010 & 0.030 & 48.5 & 2.2 \\
Search-R1 Qwen2.5-7B & 0.10 & 0.010 & 0.030 & 48.1 & 2.1 \\
\bottomrule
\end{tabular}}
\end{appblock}
\end{minipage}\par
\begin{appblock}{8.4}{8.9}{14}
\captionof{table}{Checkpoint-specific calibration and admission records for the cross-agent study. $q_U$ and $q_H$ are residual margins, while $w_+$ is the weighted-BCE positive-class weight.}

\begin{tabularx}{\linewidth}{Xrrrrrrr}
\toprule
\rowcolor[gray]{.91}
Checkpoint & $q_U$ & $q_H$ & $\kappa$ & $\rho$ & Val. cov. & Val. $H$ & $w_+$ \\
\midrule
ReAct Qwen2.5-3B & 0.021 & 0.015 & 0.008 & 0.035 & 49.6 & 2.5 & 10.9 \\
Search-R1 Qwen2.5-3B & 0.018 & 0.003 & 0.010 & 0.030 & 48.5 & 2.2 & 12.5 \\
Search-R1 Qwen2.5-7B & 0.016 & 0.011 & 0.010 & 0.030 & 48.1 & 2.1 & 11.8 \\
Search-R1 Llama-3.2-3B & 0.022 & 0.016 & 0.012 & 0.035 & 49.0 & 2.7 & 13.1 \\
SAPO Qwen2.5-3B & 0.019 & 0.013 & 0.012 & 0.030 & 47.8 & 2.4 & 12.2 \\
AutoRefine Qwen2.5-3B & 0.023 & 0.017 & 0.015 & 0.035 & 48.7 & 2.6 & 13.4 \\
MultiSearch Qwen2.5-3B & 0.020 & 0.014 & 0.012 & 0.030 & 47.6 & 2.3 & 12.7 \\
MemSearcher Qwen2.5-3B & 0.019 & 0.013 & 0.010 & 0.030 & 48.2 & 2.4 & 12.4 \\
IG-Search Qwen2.5-3B & 0.020 & 0.014 & 0.012 & 0.030 & 47.9 & 2.4 & 12.6 \\
SD-Search Qwen2.5-3B & 0.020 & 0.014 & 0.012 & 0.030 & 47.7 & 2.3 & 12.8 \\
PL-Search Qwen2.5-3B & 0.024 & 0.017 & 0.015 & 0.035 & 49.1 & 2.7 & 13.3 \\
SIGHT Qwen2.5-3B & 0.020 & 0.014 & 0.012 & 0.030 & 47.5 & 2.2 & 12.1 \\
\bottomrule
\end{tabularx}
\end{appblock}

\clearpage
\begin{appblock}{8.25}{9.6}{3}
\includegraphics[width=\linewidth]{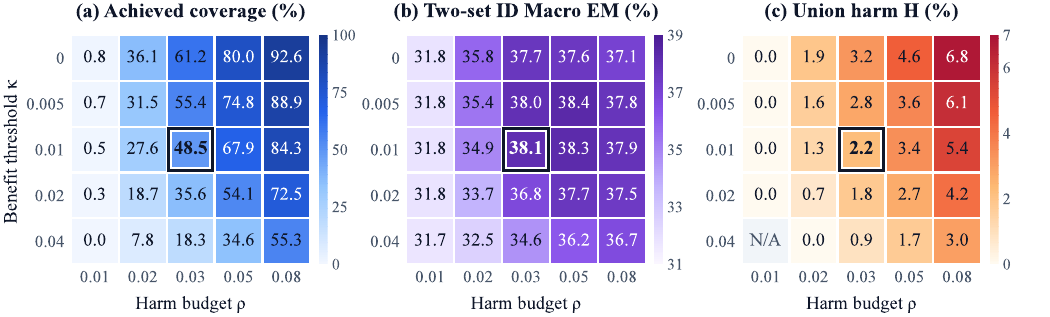}
\captionof{figure}{Qwen2.5-3B policy-validation grid. The outlined point, $(\kappa,\rho)=(0.01,0.03)$, achieves 38.1 two-set ID Macro EM, 48.5\% coverage, and 2.2\% union harm. Held-out evaluation is not used for this choice.}
\end{appblock}
\par\noindent\begin{minipage}[t]{0.52\linewidth}\vspace{0pt}\apptext
\subsection{Sensitivity to utility scalarization}
Each row recomputes the utility label from the same paired rollouts, refits the selector, recalibrates its margins, and selects thresholds on the same disjoint development splits.
\begin{appblock}{8.25}{9.6}{1.8}
\captionof{table}{Utility-label sensitivity. Rank correlation and admission overlap are measured against the prespecified default.}
\resizebox{\linewidth}{!}{%
\begin{tabular}{ccccccccc}
\toprule
\rowcolor[gray]{.91}
$\beta_R$ & $\beta_C$ & Macro & Cov. & \cw & $H$ & $\Delta$ calls & $\Delta$ tokens & Rank / overlap \\
\midrule
0.05 & 0.05 & 31.7 & 47.8 & 2.2 & 2.5 & -0.27 & -3.8\% & 0.92 / 0.84 \\
\textbf{0.10} & \textbf{0.05} & \textbf{32.0} & \textbf{48.9} & \textbf{2.1} & \textbf{2.4} & \textbf{-0.32} & \textbf{-4.4\%} & \textbf{1.00 / 1.00} \\
0.20 & 0.05 & 31.9 & 50.6 & 2.3 & 2.6 & -0.29 & -4.0\% & 0.89 / 0.81 \\
0.10 & 0.025 & 32.1 & 50.2 & 2.2 & 2.5 & -0.18 & -2.8\% & 0.95 / 0.86 \\
0.10 & 0.10 & 31.8 & 46.7 & 1.9 & 2.2 & -0.43 & -5.7\% & 0.91 / 0.80 \\
\bottomrule
\end{tabular}}
\end{appblock}
The four-set Macro varies by only 0.4 points across half-to-double coefficient changes. Larger cost weight reduces exposure and risk while saving more tool use; smaller cost weight admits more queries. The reported default was fixed before held-out evaluation rather than selected from this table.

\subsection{Sensitivity to the training harm threshold}
Held-out harm always uses the fixed evaluation threshold $\delta_{\mathrm{eval}}=0.25$; only the fitting labels change.
\begin{appblock}{8.25}{9.6}{1.6}
\captionof{table}{Training-threshold sensitivity with the held-out harm definition fixed.}
\resizebox{\linewidth}{!}{%
\begin{tabular}{cccccccc}
\toprule
\rowcolor[gray]{.91}
$\delta_{\mathrm{train}}$ & Train positive & Macro & Cov. & \cw & $H$ & $\Delta$ calls & Admission overlap \\
\midrule
0.15 & 10.8\% & 31.6 & 42.5 & 1.7 & 2.0 & -0.38 & 0.73 \\
\textbf{0.25} & \textbf{7.4\%} & \textbf{32.0} & \textbf{48.9} & \textbf{2.1} & \textbf{2.4} & \textbf{-0.32} & \textbf{1.00} \\
0.35 & 5.2\% & 32.1 & 54.6 & 2.5 & 2.9 & -0.24 & 0.70 \\
\bottomrule
\end{tabular}}
\end{appblock}
Lowering the threshold creates more positive harm labels and yields a more conservative gate. Raising it expands admission and increases held-out risk under the fixed evaluation definition.
\end{minipage}\hfill%
\begin{minipage}[t]{0.455\linewidth}\vspace{0pt}\apptext
\subsection{Sensitivity to the calibration level}
\begin{appblock}{8.25}{9.6}{6}
\captionof{table}{Residual-calibration sensitivity on Search-R1 Qwen2.5-3B. Each row refits only the calibration margins and policy-validation operating point.}
\resizebox{\linewidth}{!}{%
\begin{tabular}{ccccc}
\toprule
\rowcolor[gray]{.91}
$\alpha$ & Four-set Macro & Coverage & \cw & $H$ \\
\midrule
0.05 & 31.8 & 45.6 & 1.8 & 2.1 \\
\textbf{0.10} & \textbf{32.0} & \textbf{48.9} & \textbf{2.1} & \textbf{2.4} \\
0.20 & 31.9 & 53.4 & 2.5 & 2.9 \\
\bottomrule
\end{tabular}}
\end{appblock}
The stricter 0.05 setting lowers coverage and measured risk, whereas 0.20 increases exposure. The main quality conclusion is stable across the tested range.

\subsection{Sensitivity to shortlist size}
\begin{appblock}{8.25}{9.6}{2.1}
\captionof{table}{Shortlist-size sensitivity. Calibration always uses the maximum residual over the deployed shortlist.}
\resizebox{\linewidth}{!}{%
\begin{tabular}{rrrrrr}
\toprule
\rowcolor[gray]{.91}
$K_{\mathrm{ret}}$ & Four-set Macro & Coverage & \cw & $H$ & p95 latency (ms) \\
\midrule
3 & 31.7 & 47.2 & 2.0 & 2.3 & 4.5 \\
\textbf{5} & \textbf{32.0} & \textbf{48.9} & \textbf{2.1} & \textbf{2.4} & \textbf{5.3} \\
10 & 32.0 & 47.0 & 1.9 & 2.2 & 7.1 \\
20 & 31.8 & 42.8 & 1.7 & 2.0 & 10.8 \\
\bottomrule
\end{tabular}}
\end{appblock}
Larger shortlists create more chances to retrieve a useful card but also increase the maximum calibration residual, making the gate more conservative. Five candidates provide the best quality--latency balance in this setting.
\end{minipage}\par
\subsection{Relation to uplift and conditional-effect estimation}
The paired targets are related to uplift and conditional treatment-effect estimation because they model how an intervention changes the outcome for an individual instance. Here the intervention is whether a procedural card is shown to a fixed acting agent. Unlike observational CATE settings, both outcomes are generated under controlled offline execution with the same checkpoint, prompt, index, budget, and decoding randomness. The learned estimates remain conditional on this acting-agent configuration and should not be interpreted as agent-independent causal effects.

\clearpage
\section{Baseline and Optimization Contracts}
\label{app:baselines}

\subsection{Controlled shared-card baselines}
All rows in the controlled block use the same versioned card bank, BGE top-five candidate IDs, acting checkpoint, system prompt, tool interface, four-call budget, 2,500-token budget, and train-derived policy-validation split.
\begin{appblock}{8.25}{9.1}{3}
\captionof{table}{Controlled selector definitions.}
\begin{tabularx}{\linewidth}{@{}>{\raggedright\arraybackslash}p{.168\linewidth}X@{}}
\toprule
\rowcolor[gray]{.91}
Method & Implementation contract \\
\midrule
Similarity Cards & Scores candidates by BGE query--card cosine similarity. The top card is injected when its score exceeds a threshold selected to match \Ttwo{} coverage. \\
Historical Utility & Assigns each card its mean fitting-set paired utility and injects the highest-utility retrieved card above a validation-selected threshold. The score does not condition on the current query beyond retrieval. \\
Contextual Risk & Uses the same DeBERTa encoder, paired labels, and training budget as \Ttwo{}. It combines predictions into $s_{xm}=\hat\mu_{xm}-\gamma\hat p_{xm}$ and applies one admission threshold. $\gamma\in\{0,0.25,0.5,1,2,4\}$ and the threshold are selected on policy validation at matched coverage. It does not use separate residual-calibrated utility and harm constraints. \\
\Ttwo{} & Uses separate utility and harm heads, shortlist-wise residual margins, the benefit threshold $\kappa$, and harm budget $\rho$. It injects the eligible card with the largest lower utility score or uses no memory. \\
\bottomrule
\end{tabularx}
\end{appblock}
\subsection{Method-native experience-reuse baselines}
These rows follow each method's own memory representation and reuse rule, so they provide contextual rather than perfectly controlled comparisons.
\begin{appblock}{8.25}{9.1}{3}
\captionof{table}{Method-native baseline configurations.}
\begin{tabularx}{\linewidth}{@{}>{\raggedright\arraybackslash}p{.168\linewidth}X@{}}
\toprule
\rowcolor[gray]{.91}
Method & Recorded implementation \\
\midrule
Strong Prompt & No external memory. A task-general instruction asks the agent to decompose multi-hop questions, keep entity evidence separate, verify relation direction, and stop only after the required support is collected. \\
Raw Trajectory & Inserts the most similar sanitized source trajectory before the query. The full trace is used and memory is injected for every query. \\
Reflexion-style & Converts a verified source trajectory into a short reflection describing the observed error and corrective behavior; the most similar reflection is always inserted. \\
ExpeL-style & Extracts a conditional guideline from successful and failed trajectories and inserts the highest-similarity guideline. \\
AutoGuide-style & Retrieves a condition--guideline pair and applies a query-conditioned selection threshold. The acting policy remains frozen. \\
AdaMEM-style & Maintains an adaptive external memory and selects a task-relevant entry using the method's test-time matching rule without updating the acting model. \\
EvolveR-style (frozen) & Reuses offline-extracted principles but disables the policy-update phase. This row is intentionally labeled ``frozen'' and is not the full EvolveR training algorithm. \\
\bottomrule
\end{tabularx}
\end{appblock}
\subsection{Optimization contracts of external systems}
\begin{appblock}{8.25}{9.6}{3}
\captionof{table}{Related experience-based agents use different optimization contracts and are not ranked directly against the frozen-agent controlled block.}
\begin{tabularx}{\linewidth}{lXXXc}
\toprule
\rowcolor[gray]{.91}
Method & Trained component & Signal / optimizer & Acting model or executor & Frozen? \\
\midrule
EvolveR full & Agent policy & Experience reward; GRPO & Updated during evolution & No \\
SE-Search & Search policy & Dense reward & Updated during training & No \\
SkillGraph & Agent policy & Skill-augmented RL & Updated with skill graph & No \\
ExpGraph & Retrieval copilot & Experience utility; PPO & Executor remains frozen & Yes \\
\Ttwo{} & Two-head selector & Paired supervised labels & Executor remains frozen & Yes \\
\bottomrule
\end{tabularx}
\end{appblock}
\section{Additional Quantitative Results}
\label{app:additional_results}
\subsection{Comparison with Contextual Risk}
Macro EM gives equal weight to all four datasets. We compare both methods on the same queries at each operating point.
\begin{appblock}{8.6}{9.8}{17}
\captionof{table}{\Ttwo{} minus Contextual Risk in percentage points.}

\begin{tabularx}{\linewidth}{Xrrr}
\toprule
\rowcolor[gray]{.91}
Backbone & $\Delta$ Macro EM & $\Delta$ pooled \cw & $\Delta H$ \\
\midrule
Qwen2.5-3B & $+1.26$ & $-0.75$ & $-0.60$ \\
Qwen2.5-7B & $+1.99$ & $-1.04$ & $-0.70$ \\
\bottomrule
\end{tabularx}
\end{appblock}
Excluding Bamboogle gives average EM gains of +1.06 points on 3B and +0.88 points on 7B across the other three multi-hop datasets.

\clearpage
\subsection{Event accounting}
\begin{appblock}{8.25}{9.6}{7}
\captionof{table}{Selected-operating-point event counts pooled across three runs. \cw{} uses baseline-correct injected cases and $H$ uses all injected query--run pairs.}\label{tab:pooled-events}
\begin{tabularx}{\linewidth}{Xrrrrrr}
\toprule
\rowcolor[gray]{.91}
Setting & \cw{} events & Baseline-correct & \cw{} (\%) & Union events & Injected & $H$ (\%) \\
\midrule
Search-R1 3B + \Ttwo{} & 20 & 945 & 2.12 & 89 & 3,705 & 2.40 \\
Search-R1 7B + \Ttwo{} & 20 & 1,221 & 1.64 & 77 & 3,645 & 2.11 \\
\bottomrule
\end{tabularx}
\end{appblock}
\subsection{Offline and online cost accounting}
For one acting checkpoint, the selector-development pool contains 5,000 queries across HotpotQA and 2Wiki. With five candidate cards and three runs, sharing one no-card control across the five candidates gives
$5{,}000\times3\times(1+5)=90{,}000$ offline acting-agent rollouts. The hard per-checkpoint upper bounds are 360,000 tool calls and 225 million generated tokens.
\begin{appblock}{8.25}{9.45}{8}
\captionof{table}{Offline computation costs across all devices.}
\begin{tabularx}{\linewidth}{lXrrrr}
\toprule
\rowcolor[gray]{.91}
Component & Hardware & Wall h & GPU h & Tool calls & Generated tokens \\
\midrule
3B paired rollouts & 2$\times$H20 96GB & 31.8 & 63.6 & 231,480 & 108.6M \\
7B paired rollouts & 2$\times$H20 96GB & 47.6 & 95.2 & 229,950 & 114.8M \\
Writer, 8,000 source groups & 1$\times$H20 96GB & 2.1 & 2.1 & -- & 4.8M \\
Selector fit + calibration, 3B & 1$\times$H20 96GB & 0.7 & 0.7 & -- & -- \\
Selector fit + calibration, 7B & 1$\times$H20 96GB & 0.8 & 0.8 & -- & -- \\
\bottomrule
\end{tabularx}
\end{appblock}
These costs are paid offline. Held-out inference uses one retrieval and five selector forward passes, with no card/no-card counterfactual execution. At the 5,316-card production anchor, retrieval-plus-selector p95 is 5.3 ms.
\subsection{Cross-backbone evaluation}
\begin{appblock}{8.25}{9.6}{3}
\includegraphics[width=.76\linewidth]{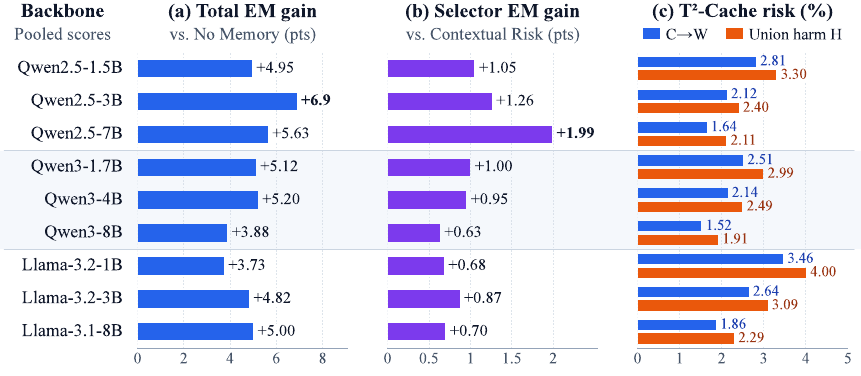}
\captionof{figure}{Cross-backbone results across nine frozen search-agent settings: total gain over No Memory, selector-specific gain over coverage-matched Contextual Risk, and \Ttwo{} intervention risk. Each effect model is fitted and calibrated for its acting checkpoint.}
\end{appblock}
\begin{appblock}{8.8}{10.5}{3}
\captionof{table}{Cross-backbone results (\%). Risk rates use counts pooled across runs as in Table~\ref{tab:pooled-events}.}
\begin{tabular*}{\linewidth}{@{\extracolsep{\fill}}lrrrrrrrrr@{}}
\toprule
& \multicolumn{1}{c}{No Memory} & \multicolumn{4}{c}{Contextual Risk} & \multicolumn{4}{c}{\Ttwo{}} \\
\cmidrule(lr){2-2}\cmidrule(lr){3-6}\cmidrule(l){7-10}
Backbone & Macro & Macro & Cov. & \cw & $H$ & Macro & Cov. & \cw & $H$ \\
\midrule
Qwen2.5-1.5B & 20.90 & 24.80 & 50.3 & 3.66 & 4.09 & 25.85 & 50.0 & 2.81 & 3.30 \\
Qwen2.5-3B & 25.1 & 30.73 & 48.4 & 2.87 & 3.00 & 31.98 & 48.9 & 2.12 & 2.40 \\
Qwen2.5-7B & 32.45 & 36.09 & 47.4 & 2.68 & 2.81 & 38.08 & 48.1 & 1.64 & 2.11 \\
\midrule
Qwen3-1.7B & 22.20 & 26.32 & 49.7 & 3.26 & 3.80 & 27.32 & 49.5 & 2.51 & 2.99 \\
Qwen3-4B & 27.60 & 31.85 & 48.6 & 2.92 & 3.10 & 32.80 & 48.7 & 2.14 & 2.49 \\
Qwen3-8B & 34.50 & 37.75 & 46.8 & 2.23 & 2.40 & 38.38 & 46.4 & 1.52 & 1.91 \\
\midrule
Llama-3.2-1B & 16.50 & 19.55 & 51.2 & 4.23 & 4.80 & 20.23 & 50.8 & 3.46 & 4.00 \\
Llama-3.2-3B & 23.50 & 27.45 & 49.3 & 3.38 & 3.80 & 28.32 & 49.1 & 2.64 & 3.09 \\
Llama-3.1-8B & 30.10 & 34.40 & 47.0 & 2.62 & 2.89 & 35.10 & 46.7 & 1.86 & 2.29 \\
\bottomrule
\end{tabular*}
\end{appblock}

\clearpage
\subsection{Memory-bank scaling protocol}
The bank-construction pool contains 8,000 train-only source-query groups. The production bank retains 5,316 accepted canonical cards from 5,316 represented groups; source groups without an accepted reusable procedure are rejected or merged during filtering. Smaller banks are nested source-group-stratified prefixes. The 10k and 20k settings use the same train-only pool and add independently verified cards from alternative trajectories, so they measure memory density rather than treating every additional card as a new task.

\paragraph{Selector and calibration protocol.}
The selector parameters are fitted once using the 5,316-card production-bank development shortlists and are then frozen across all bank sizes and replicates. For each nested bank, we rebuild the retrieval index and retrieve new top-five shortlists on the same query-disjoint calibration and policy-validation queries. Because changing the bank changes the candidate and score distributions, we recompute the residual margins $(q_U,q_H)$ from the corresponding calibration shortlists and reselect $(\kappa,\rho)$ on the corresponding policy-validation shortlists. Similarity Cards and \Ttwo{} are coverage matched separately at each bank size. The acting checkpoint, writer, prompt, tool interface, four-call budget, 2,500-token budget, data roles, and decoding settings remain fixed, and no held-out result is used for recalibration or threshold selection. This protocol tests whether one learned query--card effect model can be reused across bank sizes with lightweight bank-specific calibration, rather than whether a completely frozen gate tolerates arbitrary bank expansion.

\par\noindent\begin{minipage}[t]{0.485\linewidth}\vspace{0pt}\apptext
\begin{appblock}{9}{11.7}{3}
\captionof{table}{What changes across memory-bank sizes and replicates. At 5,316 cards, the p95 latency estimate is 5.3 ms (5.05--5.55 ms across five index builds).}
\begin{tabularx}{\linewidth}{@{}>{\raggedright\arraybackslash}p{0.42\linewidth}>{\raggedright\arraybackslash}X@{}}
\toprule
\rowcolor[gray]{.91}
Component & Bank-scaling treatment \\
\midrule
Acting agent, prompt, and tool budget & Fixed \\
Card writer and card schema & Fixed \\
Selector network parameters & Fixed after production-bank fitting \\
Nested bank and retrieval index & Rebuilt for each size and replicate \\
Calibration margins $(q_U,q_H)$ & Recomputed from bank-specific calibration shortlists \\
Admission thresholds $(\kappa,\rho)$ & Reselected on bank-specific policy-validation shortlists \\
Similarity/\Ttwo{} coverage & Matched separately at each bank size \\
Held-out evaluation queries & Fixed and never used for adaptation \\
\bottomrule
\end{tabularx}
\end{appblock}
\paragraph{Helpful Recall@5.}
The fraction of diagnostic queries whose top-five shortlist contains at least one card with positive paired utility and no observed harm across matched runs.

\paragraph{Mixed-outcome Top-5.}
The fraction of diagnostic queries whose shortlist contains both a helpful card and at least one card with observed harm. The diagnostic labels are computed post hoc on a query-disjoint set and are not used for fitting, calibration, or threshold selection.
\end{minipage}\hfill%
\begin{minipage}[t]{0.485\linewidth}\vspace{0pt}\apptext
\begin{appblock}{8.25}{9.6}{3}
\captionof{table}{Nested bank construction.}
\resizebox{\linewidth}{!}{%
\begin{tabular}{rrrrl}
\toprule
\rowcolor[gray]{.91}
Cards & \shortstack{Source-query\\groups} & \shortstack{Mean cards\\ / group} & Replicates & Role \\
\midrule
100 & 100 & 1.00 & 5 & Small-bank retrieval regime \\
300 & 300 & 1.00 & 5 & Diversity scaling \\
1,000 & 1,000 & 1.00 & 5 & Diversity scaling \\
3,000 & 3,000 & 1.00 & 5 & Diversity scaling \\
5,316 & 5,316 & 1.00 & 5 & Production anchor \\
10,000 & 8,000 & 1.25 & 5 & Diversity-to-density transition \\
20,000 & 8,000 & 2.50 & 5 & Density stress test \\
\bottomrule
\end{tabular}
}
\end{appblock}
\begin{appblock}{8.25}{9.6}{3}
\includegraphics[width=.95\linewidth]{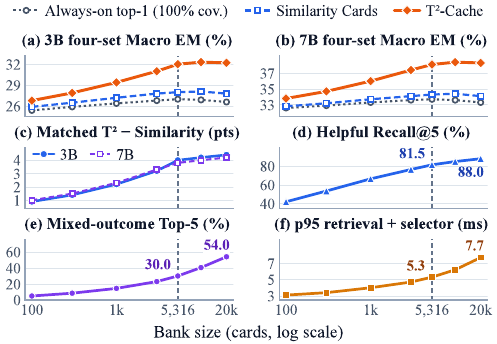}
\captionof{figure}{Memory-bank scaling with fixed selector parameters and bank-specific recalibration. Small banks are limited by whether a useful procedure can be retrieved. As density grows, Helpful Recall@5 saturates while mixed-outcome shortlists and latency continue to rise. The result shows that the learned effect model remains useful across bank sizes after lightweight recalibration, while selection becomes increasingly important in dense banks.}
\end{appblock}
\end{minipage}\par
\section{Additional Ablations}
\label{app:additional_ablations}

\subsection{Exact ablation implementations}
All component variants use the same acting checkpoint, versioned bank, retrieved top-five candidate identifiers, selector capacity, fitting/calibration/policy-validation queries, held-out queries, prompt, tool budget, token budget, and decoding settings as the full model. When removing a component changes raw intervention coverage, only the admission thresholds are retuned on the policy-validation split to match the full method's coverage; held-out results are never used for this matching.

For the \textbf{No paired labels} variant, the same query--card examples and card-conditioned rollouts are retained, but the no-card controls are removed from the training targets. The utility head predicts the absolute card-conditioned utility
$\widetilde U_{xm}=|S|^{-1}\sum_{s\in S} U(T^m_{xs}),$ and the harm head predicts the absolute adverse-outcome frequency
\[
\widetilde H_{xm}=|S|^{-1}\sum_{s\in S}
\mathbf 1\left[
\substack{Y(T^m_{xs})=0\ \lor\ F1(T^m_{xs})<0.75\\
\lor\ V(T^m_{xs})=1}
\right].
\]
This variant can learn whether a card-conditioned trajectory looks good or bad, but not whether showing the card improves or harms the same agent relative to its no-card behavior.

\clearpage
For the \textbf{No five-field card} variant, the exact text contained in Trigger, Action, Avoid, Stop, and Evidence is concatenated into one unlabeled natural-language paragraph. Field names and field-boundary separators are removed, while the procedural content, approximate token length, retriever, selector architecture, and training procedure remain unchanged. The comparison therefore removes the explicit five-field structure without replacing it with less information.
\par\noindent\begin{minipage}[t]{0.495\linewidth}\vspace{0pt}\apptext
\begin{appblock}{8.25}{9.25}{3}
\captionof{table}{Operational definitions of the coverage-aligned component ablations.}
\begin{tabularx}{\linewidth}{@{}>{\raggedright\arraybackslash}p{0.27\linewidth}X@{}}
\toprule
\rowcolor[gray]{.91}
Variant & Exact implementation \\
\midrule
No paired labels & Train the same two-head selector on $\widetilde U_{xm}$ and $\widetilde H_{xm}$ from card-conditioned outcomes only; no-card controls and paired differences are not used as targets. \\
No harm head & Remove the harm head and weighted-BCE term. Rank and gate cards using the calibrated utility score only, with the utility threshold retuned on policy validation for matched coverage. \\
No residual calibration & Use raw predictions $\hat\mu_{xm}$ and $\hat p_{xm}$ with fixed selector weights ($q_U=q_H=0$), retuned on the $0.005$-step grid (selecting $(0.030,0.020)$ vs.\ full effective raw $(0.028,0.027)$); additive margins can be absorbed into thresholds on a finer grid. \\
No five-field card & Concatenate the same five field contents into one unlabeled paragraph, removing field names and boundaries but preserving content and approximate length. \\
No Avoid & Remove only the Avoid text and marker; retain Trigger, Action, Stop, and Evidence. \\
No Stop & Remove only the Stop text and marker; retain Trigger, Action, Avoid, and Evidence. \\
No Evidence & Remove only the Evidence text and marker; retain Trigger, Action, Avoid, and Stop. \\
\bottomrule
\end{tabularx}
\end{appblock}
\end{minipage}\hfill%
\begin{minipage}[t]{0.482\linewidth}\vspace{0pt}\apptext
\begin{appblock}{8.25}{9.6}{6.3}
\captionof{table}{Coverage-aligned ablation values.}
\resizebox{\linewidth}{!}{%
\begin{tabular}{lrrrr}
\toprule
\rowcolor[gray]{.91}
Variant & $\Delta$ Macro & Coverage & \cw & $H$ \\
\midrule
Full \Ttwo{} & 0.00 & 48.9 & 2.1 & 2.4 \\
No paired labels & -1.23 & 49.3 & 4.6 & 5.0 \\
No harm head & -0.38 & 48.9 & 3.8 & 4.1 \\
No residual calibration & -0.31 & 48.8 & 3.2 & 3.6 \\
No five-field card & -1.09 & 48.7 & 3.9 & 4.2 \\
No Avoid & -0.51 & 48.9 & 3.4 & 3.7 \\
No Stop & -0.69 & 49.1 & 3.1 & 3.4 \\
No Evidence & -0.93 & 48.8 & 3.3 & 3.6 \\
\bottomrule
\end{tabular}}
\end{appblock}
\paragraph{No-abstention diagnostic.}
The no-abstention variant injects on 100\% of queries and is therefore not coverage aligned. Relative to the full method, its four-set Macro changes by -0.07 points, with 3.6\% \cw{} and 4.5\% union harm. It is reported only to show the effect of removing the option to use no memory, not as a component comparison at matched exposure.

\paragraph{Interpretation.}
The ablations separate three roles: paired labels provide the effect-oriented learning signal, the harm head and residual calibration control when memory should not be used, and the five-field card supplies a complete procedure. The largest field-level loss comes from removing Evidence, followed by Stop and Avoid, showing that a general recommendation is not sufficient without support and completion requirements.
\end{minipage}\par
\begin{appblock}{8.25}{9.6}{3}
\includegraphics[width=.73\linewidth]{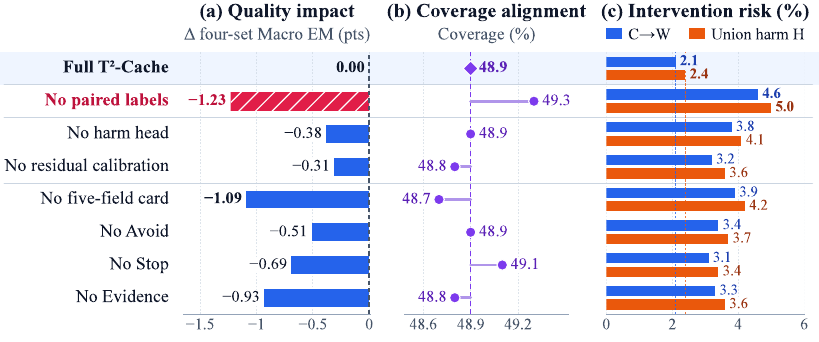}
\captionof{figure}{Coverage-aligned component ablations on Qwen2.5-3B. \cw{} is conditioned on baseline-correct injected trajectories; union harm uses all injected queries.}
\end{appblock}
\endgroup
\end{document}